\documentclass{article} 
\usepackage{iclr2027_conference,times}

\usepackage{amsmath,amsfonts,bm}

\def\eqref#1{equation~\ref{#1}}

\def\1{\bm{1}}

\DeclareMathAlphabet{\mathsfit}{\encodingdefault}{\sfdefault}{m}{sl}
\SetMathAlphabet{\mathsfit}{bold}{\encodingdefault}{\sfdefault}{bx}{n}

\newcommand{\E}{\mathbb{E}}

\usepackage{graphicx}
\usepackage{hyperref}
\usepackage{enumitem}
\usepackage{url}
\usepackage{booktabs}
\usepackage{subcaption}
\usepackage{xcolor}
\definecolor{revisionblue}{HTML}{0000FF}

\newcommand{\simplex}{\triangle}
\newcommand{\dt}{\Delta t}

\newcommand{\noop}{\textsc{no-op}}
\newcommand{\sub}{\textsc{sub}}
\newcommand{\del}{\textsc{del}}
\newcommand{\logsumexp}{\mathrm{logsumexp}}

\usepackage{tikz}
\usetikzlibrary{positioning,arrows.meta,calc}

\definecolor{tealfill}{HTML}{E1F5EE}\definecolor{tealline}{HTML}{0F6E56}\definecolor{tealtext}{HTML}{085041}
\definecolor{coralfill}{HTML}{FAECE7}\definecolor{coralline}{HTML}{993C1D}\definecolor{coraltext}{HTML}{712B13}
\definecolor{grayfill}{HTML}{F1EFE8}\definecolor{grayline}{HTML}{5F5E5A}\definecolor{graytext}{HTML}{444441}
\definecolor{phgray}{HTML}{888780}

\usepackage[most]{tcolorbox}

\definecolor{insightblue}{HTML}{1F6FD0}

\newtcolorbox{insightbox}{
    enhanced,
    colback=insightblue!5!white,
    colframe=insightblue,
    boxrule=0pt,
    frame hidden,
    borderline west={2pt}{0pt}{insightblue},
    arc=2pt,
    outer arc=2pt,
    sharp corners=west,
    boxsep=0pt,
    left=8pt,
    right=6pt,
    top=3pt,
    bottom=3pt,
    before skip=5pt,
    after skip=5pt,
    width=\linewidth,
    fontupper=\normalfont\normalsize
}

\newcommand{\insight}[2]{%
    \begin{insightbox}
    {\sffamily\bfseries\color{insightblue!85!black}
    Insight~#1.}\enspace #2%
    \end{insightbox}%
}

\title{Steering Flexible-Size Molecular Generation\\via RL on Trans-Dimensional Flows}

\author{
Adrien Goldszal\textsuperscript{1,2}\thanks{Corresponding author:
\href{mailto:adrien.goldszal@polytechnique.edu}{adrien.goldszal@polytechnique.edu}.
Work conducted during an internship at ETH Zürich.}
\qquad
Malte Franke\textsuperscript{3,4}
\qquad
\mbox{Andreas Krause\textsuperscript{3,4}}
\\[2pt]
\textsuperscript{1}Ecole Polytechnique
\quad
\textsuperscript{2}Université Paris Sciences et Lettres
\quad
\textsuperscript{3}ETH Zürich
\quad
\textsuperscript{4}NCCR Catalysis
}

\iclrfinalcopy 

\begin{document}
\raggedbottom

\maketitle
\lhead{Preprint}

\begin{abstract}
\looseness -1 Flexible-size generative models for structure-based molecular design allow size to adapt to the target objective, opening opportunities to out-of-distribution scientific discovery. However, steering such trans-dimensional processes with reinforcement learning (RL) requires accounting for actions that can change the state's dimension along the generative trajectory, such as insertions and deletions. We introduce Transdimensional Flow Policy Optimization (TFPO), formulating RL finetuning of flexible-size generative models as a parameterized-action Markov decision process, in which discrete structural decisions select an action-space component and where variables such as continuous positions and discrete atom types and bonds are sampled conditionally within it. We instantiate TFPO on Morph, a trans-dimensional 3D molecular generator, and derive its corresponding per-step policy density. Across three settings, we evaluate TFPO and show through controlled ablations that directly optimizing dimension-changing decisions benefits both explicit size control and downstream property optimization. On QM9, we steer the model far beyond the pretraining size support, generating viable structures $4 \times$ larger than the training support mean. On GEOM-Drugs, RL with verifiable rewards increases strict validity from 93.1\% to 98.2\% while decreasing the strain energy and preserving the pretrained
distribution. For pocket-conditioned ligand generation, fine-tuning the structural policy improves binding efficiency and successfully adapts ligand size to the target protein pocket.
\end{abstract}

\addtocontents{toc}{\protect\setcounter{tocdepth}{-1}}

\section{Introduction}
\label{sec:intro}
\begin{figure*}[h!]
    \centering
    \includegraphics[width=\textwidth]{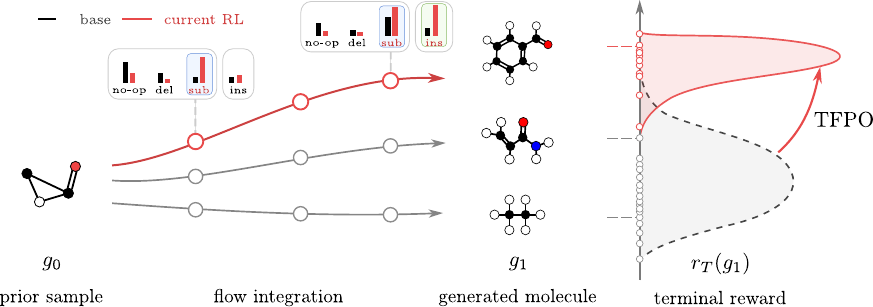}
    \caption{Reinforcement learning guided trans-dimensional generation of geometric graphs. From a prior graph ($g_0$), the generator updates molecular structure and atom count along a trajectory by sampling insertion, deletion, and substitution decisions while moving atoms in Euclidean space. TFPO uses group-relative advantages to shift the base distribution towards higher-reward molecules.}
    \label{fig:transdimensional-steering}
\end{figure*}
Generative models play a key role in accelerating molecular and materials design, but their practical value lies beyond matching the data distribution: most applications require steering the generation toward downstream objectives such as binding affinities, structural validity, or synthesizability. Reinforcement Learning (RL) provides a principled framework to optimize such objectives, with recent work showing how to cast diffusion and flow-matching trajectories as Markov Decision Processes (MDPs) amenable to policy-gradient methods ~\citep{black2024training,liu2025flowgrpo}.

Recent approaches to structure-based molecular design operate on geometric graphs --- multi-modal states that combine continuous geometry with discrete attributes.  
After drawing the number of atoms from the empirical distribution, most models generate molecules in a fixed-size space.
Modeling insertion and deletion events that move the trajectory between state-space components of different dimensionality increases the model's exploration capabilities.  Morph~\citep{franke2026generative} realizes this construction by coupling a coordinate flow, discrete graph edits, and dimension-changing jumps to generate variable-size 3D molecular graphs. 

Existing reward-guided methods address fixed-cardinality continuous, discrete, or multi-modal generators, as well as variable-length categorical processes \citep{zhu2026graphgrpo, wang2026d2, tang2026a2d2}. Yet, RL policies for geometric graph generators that couple continuous coordinates and discrete attributes with dimension-changing jumps remain unexplored. Steering these generators could enable out-of-distribution scientific discovery: by controlling insertion and deletion, RL can adapt molecular size to the target property without requiring a predefined target size distribution, potentially reaching sizes beyond those observed
during pretraining. This raises a central question:

\begin{center}
\emph{How can reinforcement learning jointly optimize molecular structure and size along a generative trajectory, and how does this flexibility benefit molecular design?}
\end{center}

We introduce Transdimensional Flow Policy Optimization
(TFPO), applying policy-gradient methods to flexible-size geometric generators through an explicit trans-dimensional policy formulation. Our contributions are:

\begin{enumerate}[labelindent=0pt, leftmargin=*]
    \item We cast the trans-dimensional multimodal generative trajectory as an MDP using the parameterized-action-space formalism and derive a tractable per-step policy density, jointly accounting for coordinate flows, discrete graph edits, and insertion/deletion jumps.

\item We demonstrate the capabilities of TFPO through size extrapolation beyond the pretraining support, molecular quality improvement while preserving the pretrained size distribution, and improved protein-pocket binding efficiency with bidirectional ligand size adaptation.

\item Through controlled ablations we show the benefit of directly optimizing insertion and deletion decisions. Direct structural gradients substantially improve cardinality extrapolation on QM9 and improve pocket-binding affinity under a reward without an explicit size
target on CrossDocked.
\end{enumerate}

\section{Trans-dimensional MDPs for Flexible-Size Geometric Graph Generation}
\label{sec:morph_policy}

Flexible-size generative models jointly model the number of atoms and the molecule's geometry, allowing molecular size to respond to the target objective. For policy-gradient fine-tuning, the action can therefore vary in dimension and composition across steps: at each step the policy samples a structural decision that determines the successor's cardinality (e.g. by inserting, substituting or deleting an atom) and, depending on the decision, also determines the change of continuous and discrete variables. The per-step density must therefore be defined on a state-dependent action space. We formalize this structure for general trans-dimensional processes before instantiating it for molecular generation with Morph~\citep{franke2026generative}.

\subsection{Trans-Dimensional Generative MDPs}
\label{sec:policy}

We cast a time-discretized generative process as a finite-horizon MDP defined by the tuple $(\mathcal{S},\mathcal{A},\rho_0,P,R)$ where $\mathcal{S}$ is the state space, $\mathcal{A}$ is the action space, $\rho_0$ is the initial-state distribution, $P$ is the transition kernel, and $R$ is the reward. 
We call the current object being generated the generative state and denote its state space by
\begin{equation}
  \mathcal{X}=\bigsqcup_{n\geq1}\mathcal{X}_n
\label{eq:generic_state_space}
\end{equation}
where $\mathcal{X}_n$ contains states with $n$ elements. At integration step $k$, the generative state is $x_k\in\mathcal{X}_{n_k}$, and enters the MDP as $s_k=(x_k,t_k)\in\mathcal{S}$. Dimension-changing events may move the process between state-space components, such that $n_{k+1}\neq n_k$ and the dimensions of the generative state and action may vary along a trajectory.

We model the state-dependent action space using the parameterized-action-space formalism~\citep{masson2016reinforcement,hausknecht2016deep}. We define $\mathcal{A}(s)\subseteq\mathcal{A}$ as the set of actions admissible at state $s$, and $\Gamma(s)$ the set of possible discrete structural decisions. Then let $\gamma\in\Gamma(s)$ be a discrete structural decision, and $\mathcal{A}_\gamma(s)$ be the space of content variables available under that decision. An action is a pair $a=(\gamma,\eta)$ with $\eta\in\mathcal{A}_\gamma(s)$, such that
\begin{equation}
  \mathcal{A}(s)
  =
  \bigsqcup_{\gamma\in\Gamma(s)}
  \left(\{\gamma\}\times\mathcal{A}_\gamma(s)\right).
\label{eq:parameterised_action_space}
\end{equation}
The action-space components may differ both in dimension and in the continuous and discrete variables they contain. A policy on this space can be viewed as a mixture over these components~\citep[App.~B.5]{eisenach2019marginal}. Its density at $a=(\gamma,\eta)$ factorizes as $\pi_\theta(a\mid s)=\pi_\theta(\gamma\mid s)\, \pi_\theta(\eta\mid s,\gamma)$.

\looseness=-1 Here, the first factor is the probability of selecting the structural decision and hence the corresponding action-space component, and the second is the conditional density of its content variables. In our trans-dimensional setting, $\gamma$ specifies which elements of $x_k$ persist, are deleted, or are created, while $\eta$ contains the continuous and discrete content defined for that structural decision. Because $\gamma$ is sampled by the policy rather than supplied by the transition kernel, its probability contributes to $\log\pi_\theta(a_k\mid s_k)$. Thus, every realized structural decision, including choosing not to perform an action (no-op), contributes to the policy score, whereas a content variable is scored only when it is present in $\mathcal{A}_\gamma(s)$.

In this work, we consider terminal rewards $r(x_T)$, and assume $\rho_0$ and $P$ do not depend on $\theta$. Writing $T$ for the number of integration steps, let $\tau=(s_0,a_0,\ldots,s_T)$ denote a trajectory with induced distribution $p_\theta(\tau)$, the objective and its policy gradient are:
\begin{equation}
  J(\theta)=\E_{\tau\sim p_\theta}\bigl[r(x_T)\bigr],
  \qquad
  \nabla_\theta J(\theta)
  =\E_{\tau\sim p_\theta}\Bigl[
    r(x_T)\sum_{k=0}^{T-1}
    \nabla_\theta\log\pi_\theta(a_k\mid s_k)
  \Bigr]
\label{eq:rl_objective}
\end{equation}
The action enters the estimator only through the scalar $\log\pi_\theta(a_k\mid s_k)$ so neither its varying dimension nor its mix of continuous and discrete channels need estimator-specific treatment.

\subsection{Generator and Trajectory MDP on Molecular Graphs}
\label{sec:morph_mdp}

\paragraph{Molecular state space.}
Let $\mathsf{A}$, $\mathsf{B}$, and $\mathsf{C}$ be the sets of atom types, bond types and formal charges. A molecule with $n$ atoms is represented as an indexed geometric graph $g=(n,V,E)$ where $V=(p_i)_{i=1}^n$, $p_i =(a_i,x_i)\in\mathsf{A}\times\mathbb{R}^3$, and $E=[e_{ij}]_{i,j=1}^n\in\mathcal{S}_n(\mathsf{B})$, with $\mathcal{S}_n(\mathsf{B})$ the set of symmetric $n\times n$ bond-type matrices. Writing $\mathbb{R}_0^{n\times3}$ for the zero-center-of-mass coordinate space and $n_{\max}$ for the maximum atom count used in practice, the indexed, centered MDP generative state space is:
\begin{equation}\label{eq:statespace}
  g\in\mathcal{G}
  =
  \bigsqcup_{n=1}^{n_{\max}}
  \mathsf{A}^n
  \times\mathbb{R}_0^{n\times3}
  \times\mathcal{S}_n(\mathsf{B}).
\end{equation}
This is an instance of ~\eqref{eq:generic_state_space}, with
$\mathcal{X}_n= \mathsf{A}^n\times\mathbb{R}_0^{n\times3}\times\mathcal{S}_n(\mathsf{B})$. At integration step $k$, let $g_k\in\mathcal{G}$ denote the generative state and $n_k$ its number of atoms with the corresponding MDP state $s_k=(g_k,t_k)$. Formal charges are terminal readouts and are not part of the evolving state space. 

\paragraph{Action.} At each step, Morph may substitute or delete existing atoms, substitute bonds, and insert new atoms. Let $d=(d_i)_{i=1}^{n_k}$ denote the node-edit decisions, with $d_i\in\{\noop,\sub,\del\}$, and let $z=(z_i)_{i=1}^{n_k}$ denote the
insertion decisions, with $z_i\in\{0,1\}$. We define $S$ the set of surviving atoms, $I$ the set of sites inserting new atoms, and $E_S(d)$ the set of unordered pairs of surviving atoms:
\[
S=\{i:d_i\neq\del\},
\qquad
I=\{i:z_i=1\}
\qquad
E_S(d)=\{(i,j): i<j,\ i,j\in S\}
\]
Conditional on $d$, let $b=(b_{ij})_{(i,j)\in E_S}$ denote the bond-edit decisions, with $b_{ij}\in\{\noop,\sub\}$. The structural decision $\gamma=(d,b,z)$ is therefore:
\begin{equation}
  \gamma=(d,b,z)\in\Gamma_{n_k}
  :=
  \bigsqcup_{d\in\{\noop,\sub,\del\}^{n_k}}
  \{d\}\times
  \{\noop,\sub\}^{E_S(d)}
  \times
  \{0,1\}^{n_k}.
\label{eq:morph_gamma}
\end{equation}
A node $i$ may simultaneously satisfy $d_i=\del$ and $z_i=1$, where the existing atom is deleted and the new atom inserted at that site remains in the successor. The structural decision $\gamma$ then selects the action-space component:
\begin{equation}
\begin{aligned}
  \mathcal{A}_\gamma(s_k)
  ={}&
  \underbrace{\mathbb{R}^{3|S|}}_{\text{surviving positions}}
  \times
  \underbrace{\mathsf{A}^{\,|\{i:d_i=\sub\}|}}_{\text{substituted atom types}}
  \times
  \underbrace{\mathsf{B}^{\,|\{(i,j)\in E_S:b_{ij}=\sub\}|}}
    _{\text{substituted bond types}}
  \\[-1pt]
  &\times
  \underbrace{(\mathbb{R}^{3}\times\mathsf{A})^{|I|}}
    _{\text{inserted atoms}}
  \times
  \underbrace{\mathsf{B}^{\,|I||S|}}
    _{\text{inserted--existing edges}}
  \times
  \underbrace{\mathsf{B}^{\,\binom{|I|}{2}}}
    _{\text{inserted--inserted edges}} .
\end{aligned}
\label{eq:action_fibre}
\end{equation}
Here $\mathsf{B}$ includes the no-bond type, so every new atom pair carries one bond-type variable. The successor contains $n_{k+1}=|S|+|I|$ atoms. At the terminal step, the component additionally contains $\mathsf{C}^{\,n_{k+1}}$ for the final formal charges; intermediate charge predictions are not action variables because they are neither observed by the model nor retained in the generated output.

\begin{figure*}[t]
  \centering
  \includegraphics[
    width=\textwidth
  ]{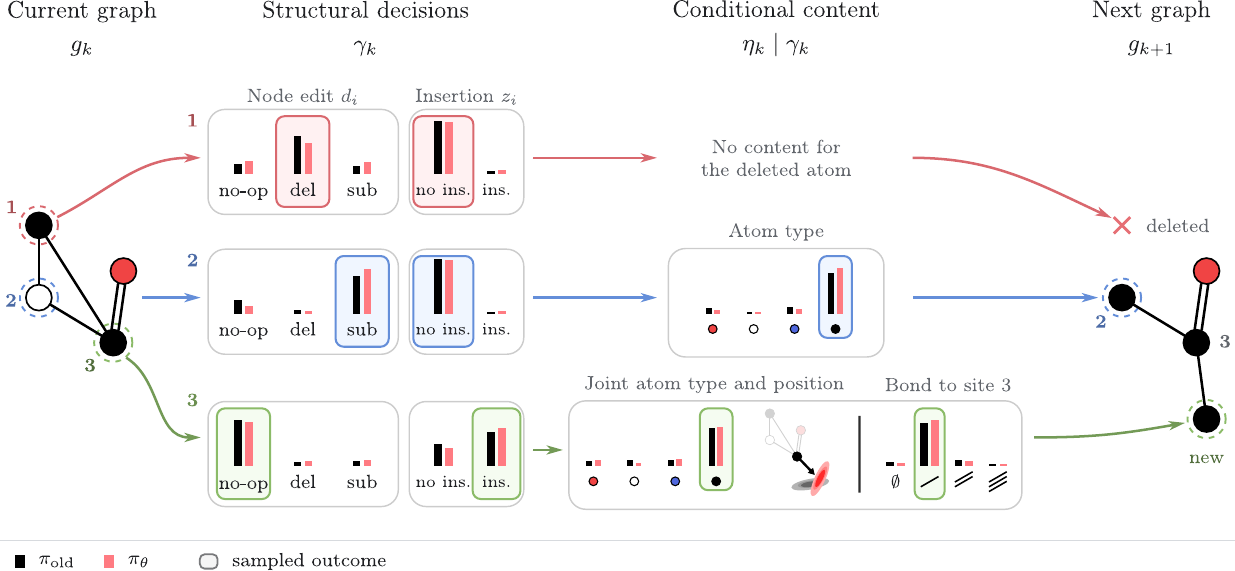}
  \caption{A trans-dimensional action $a_k=(\gamma_k,\eta_k)$ in Morph. The structural decision $\gamma_k$ selects the action-space component, while the conditional content $\eta_k$ specifies updated coordinates, substituted atom and bond types, and the position, type, and incident bonds of inserted atoms, yielding $g_{k+1}$. Non-highlighted structural decisions are no-ops. Movement is not shown for simplicity.}

  \label{fig:transdimensional-action}
\end{figure*}

\subsection{Per-Step Policy Density}
\label{sec:policy_logprob}

For an action $a_k=(\gamma_k,\eta_k)$, we separate the conditional content $\eta_k$ into the coordinate updates of surviving atoms and the remaining content variables. The policy factorization then yields:
\begin{equation}
  \log\pi_\theta(a_k\mid s_k)
  =
  \log\pi_\theta^{\mathrm{struct}}
  + \log\pi_\theta^{\mathrm{coord}}
  + \log\pi_\theta^{\mathrm{content}}
\label{eq:step_complete}
\end{equation}
where $\log\pi_\theta^{\mathrm{struct}}$ scores $\gamma_k$, $\log\pi_\theta^{\mathrm{coord}}$ scores the stochastic coordinate updates of surviving atoms, and $\log\pi_\theta^{\mathrm{content}}$ scores the remaining variables sampled conditionally on $\gamma_k$, including substitutions, inserted atoms and edges, and, at the terminal step, charges. Per-channel scoring domains and explicit distributions are given in Appendix~\ref{app:discrete}.

\paragraph{Positions.}
Following RL finetuning of continuous flow-based policies~\citep{liu2025flowgrpo, zhang2025reinflow}, we add stochastic noise to the deterministic coordinate update to enable spatial exploration, here with a fixed variance Gaussian kernel $\sigma_{explore}$. Using $\dt=t_{k+1}-t_k$ and defining $\hat{x}_{1,i}$ the predicted clean position, for each surviving atom $i\in S$:
\begin{equation}
  x_{i,t+\dt}\sim
  \mathcal{N}\!\bigl(x_{i,t}+\hat{v}_i\,\dt,\;\sigma_{\mathrm{explore}}^{2}I\bigr),
  \qquad
\hat{v}_i=\frac{\hat{x}_{1,i}-x_{i,t}}{1-t},
\label{eq:pos_policy}
\end{equation}

\paragraph{Structural decisions and conditional content.} Morph's continuous-time edit rates are discretized into categorical or Bernoulli distributions over the structural decisions $d$, $b$, and $z$ (Appendix~\ref{app:rate_scaling}). Every realized decision contributes to $\log\pi_\theta^{\mathrm{struct}}$, including no-op's and non-selected insertions. The conditional-content term contains only variables present in the selected component $\mathcal{A}_\gamma(s_k)$.

Importantly, the policy action is defined only in terms of the realized structural decision and the molecular content. We therefore marginalize out latent auxiliary variables not contained in the final policy action. For example, inserting an atom requires sampling the joint of position and type from a typed Gaussian mixture ($K$ components indexed by $\ell$, weights $w_\ell$), where the mixture component is marginalized out:
\begin{equation}
  \log\pi_\theta^{\mathrm{ins}}(x,a)
  =
  \logsumexp_\ell\Bigl[
    \log w_\ell
    + \log\mathcal{N}(x\mid\mu_\ell,\sigma_\ell^2 I)
    + \log p_{\mathrm{atom},\ell}[a]
  \Bigr],
\label{eq:logp_gmm}
\end{equation}
with an additional term $\log p_{\mathrm{charge},\ell}[c]$ at the terminal step, where charges enter $g_T$. Bonds involving inserted atoms are scored analogously under their marginal mixture distributions (Appendix~\ref{app:discrete}).

\subsection{RL Algorithm Instantiation}
\label{sec:rl}

We instantiate TFPO using Group-Relative Policy Optimization (GRPO)~\citep{shao2024deepseekmath} with a clipped surrogate objective and a reference-policy penalty toward the pretrained model $\pi_{\mathrm{ref}}$. At each update, we sample a batch of $B$ trajectories under the rollout policy $\pi_{\mathrm{old}}$, partitioned into groups of $G$ trajectories sharing the same prior graph $g_0\sim\rho_0$. 
For each realized action $a_k^i$, we define the group-relative advantage and per-step importance ratio:
\begin{equation}
\hat{A}_i =
\frac{r(g_T^i)-\mu_i}
{\sigma_i+\delta},
    \qquad
    (\mu_i,\sigma_i)=
    \operatorname{mean,std}
    \bigl\{r(g_T^{i'})\bigr\}_{i'\in\mathrm{grp}(i)},
    \qquad
    \rho_k^i(\theta)=
    \frac{\pi_\theta(a_k^i\mid s_k^i)}
         {\pi_{\mathrm{old}}(a_k^i\mid s_k^i)} .
\label{eq:grpo_terms}
\end{equation}

We use $\delta=10^{-6}$ for numerical stability. When all rewards within a group are identical, $\hat{A}_i=0$, and the group contributes no reward-driven policy-gradient signal. We optimize the clipped objective:
\begin{equation}
    \mathcal{L}(\theta)
    =
    -\frac{1}{B}\sum_{i=1}^{B}\frac{1}{T}\sum_{k=0}^{T-1}
    \min\!\Bigl(
        \rho_k^i(\theta)\,\hat A^i,\,
        \mathrm{clip}\!\left(
            \rho_k^i(\theta),1-\epsilon,1+\epsilon
        \right)\hat A^i
    \Bigr)
    +
    \beta\,
    \widehat D_{\mathrm{KL}}
    \!\left(
        \pi_\theta \,\|\, \pi_{\mathrm{ref}}
    \right),
\label{eq:grpo_loss}
\end{equation}
where $\epsilon$ is the clipping threshold and $\beta$ controls the strength of reference regularization. The log densities entering the importance ratio in~\eqref{eq:grpo_terms} are computed using the factorization in~\eqref{eq:step_complete}. Re-scoring evaluates the numerator and denominator at the same realized action $a_k=(\gamma,\eta_k)$. Both densities therefore lie on the same action-space component selected by $\gamma$. The construction of the reference-policy penalty is detailed in Appendix~\ref{app:rl_details}.

\section{Experiments}
\label{sec:results}

\looseness -1 We investigate three complementary aspects of reward-guided flexible-size generation, both when size is an explicit optimization objective and an adaptive degree of freedom for property-driven molecular design. (1) We study whether directly optimizing dimension-changing decisions enables cardinality extrapolation beyond the pretraining support. (2) We examine whether verifiable rewards can improve molecular quality while preserving the pretrained distribution (3) We assess whether learning dimension-changing decisions benefits downstream molecular optimization when the desired size is not known beforehand. 

\subsection{Cardinality Extrapolation Beyond the Training Support}
\label{sec:natoms}

We first investigate whether direct reward supervision of dimension-changing decisions enables the generator to reach molecular sizes substantially beyond those observed during pretraining.

\paragraph{Setup.} We pretrain Morph on QM9 \citep{ramakrishnan2014qm9}, a dataset of more than 100k small organic molecules, containing at most 29 atoms, and optimize final atom count, assigning zero reward to RDKit invalid molecules.  We apply a canonical-SMILES diversity penalty by adopting the occurrence-bucketed penalization strategy introduced by REINVENT~\citep{loeffler2024reinvent} to discourage mode collapse onto a single large scaffold.  We repeat this finetuning process multiple times in a curriculum fashion, each model being KL-anchored to its previously trained version.

To isolate the contribution of trans dimensional policy optimization, we compare full TFPO against two same-backbone ablations: (A1) stopping insertion/deletion gradients through the structural policy score, and (A2) sampling insertion/deletion decisions from the frozen reference policy. We additionally evaluate a fixed-cardinality SemlaFlow \citep{irwin2025semlaflow} baseline with an externally optimized size distribution using a Thompson-sampling bandit based on \citep{Wang2026Controllable}. All experiments use the same reward and RL fine-tuning budget, with three independent training seeds on 600 RL updates. Further details are provided in Appendix \ref{app:qm9-details}.

\begin{figure}[t]
    \centering
    \includegraphics[width=\linewidth]
{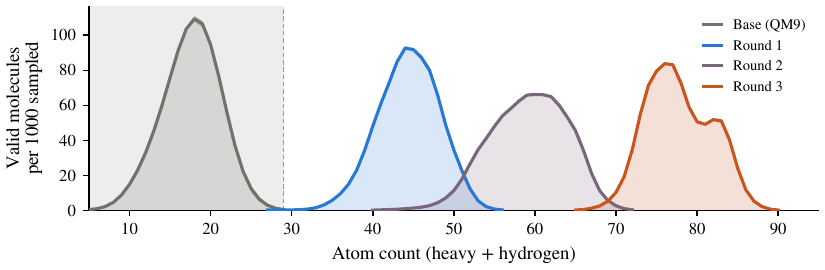}
\centering\small
\begingroup
\setlength{\tabcolsep}{4pt}
\begin{tabular}{lccccc}
\toprule
& Mean Atoms & Max & Validity $\uparrow$
& \textsc{PoseBusters} $\uparrow$ & Div. $\uparrow$ \\
\midrule
Base (QM9) & 17.6 & 27 & 0.990
& 0.936 & 0.897 \\
\midrule
TFPO, R1 & $44.4 \pm 2.7$ & 53
& $0.905 \pm 0.033$
& $0.900 \pm 0.038$ & 0.779 \\
TFPO, R2 & $59.5 \pm 4.7$ & 71
& $0.871 \pm 0.095$
& $0.859 \pm 0.108$ & 0.739 \\
TFPO, R3 & $\mathbf{77.7 \pm 3.8}$ & 86
& $0.866 \pm 0.035$
& $0.823 \pm 0.049$ & 0.714 \\
\midrule
A1: stop-grad, R3 & $36.8 \pm 4.3$ & 50
& $0.976 \pm 0.004$
& $0.974 \pm 0.005$ & 0.821 \\
A2: ref. rates, R3 & $31.5 \pm 1.8$ & 41
& $0.952 \pm 0.018$
& $0.947 \pm 0.018$ & 0.842 \\
\midrule
SemlaFlow + bandit, R3 & $13.4 \pm 2.4$ & 21
& $0.001 \pm 0.001$
& 0.000 & 0.708 \\
\bottomrule
\end{tabular}

\endgroup

    \caption{\textbf{Steering QM9 beyond the training size support.}
    Top: atom-count distributions across the size curriculum. RDKit-valid molecules only, 1000 generated per seed. Line is the mean density over 3 training seeds, band $\pm1$ std. Unit-width bins are convolved with a Gaussian of $\sigma=1.6$ atoms. Bottom: corresponding metrics averaged over seeds including final-round structural ablations and the SemlaFlow baseline.}
    \label{fig:natoms_hist}
\end{figure}

\insight{1}{
Directly optimizing insertion and deletion enables
molecular size extrapolation far beyond the pretraining support while retaining substantial geometric validity.
}

\paragraph{Results.} Figure~\ref{fig:natoms_hist} shows the atom-count distribution of the QM9-pretrained base model and of each curriculum round, and reports the corresponding metrics. The pretrained model is concentrated between 13 and 23 atoms, while the curriculum rounds move the distribution to a mean of $77.7 \pm 3.8$ atoms --- $4.4\times$ the training mean
and entirely outside the training support.
 This confirms that the trans-dimensional policy gradient propagates reward through insertion and deletion decisions, enabling extrapolation to molecular sizes beyond those represented in the training data.

Chemical validity remains high across rounds
($0.905$ to $0.866$), while PoseBusters \citep{buttenschoen2024posebusters}validity decreases from $0.900$ to $0.823$. Despite the QM9 reward containing no geometric term and geometry not being directly optimized, the results showcase substantial size and geometry extrapolation.

The ablations highlight the importance of structural
policy optimization and the benefit of directly optimizing dimension-changing decisions: after three rounds, A1 and A2 reach only $36.8$ and $31.5$ atoms, respectively, compared with $77.7$ for full TFPO, with the gap widening across rounds. SemlaFlow initially grows to $28.5$ atoms in round 1, but subsequently collapses to $13.4$ atoms at only $0.001$ validity by round 3.  Full ablations are reported in Appendix~E.

    \subsection{Improving Molecular Quality with Verifiable Rewards}
    \label{sec:geom-validity}
    
    Having demonstrated that TFPO can substantially shift the molecular size distribution, we next investigate whether it can improve molecular quality when size itself is not a design objective.
    
    \paragraph{Setup.} We pretrain a Morph model on GEOM-Drugs~\citep{axelrod2022geom}, then fine-tune it using a strict binary validity reward (RDKit sanitizable, single fragment, radical-free) on the final generated molecule. Fine-tuning proceeds over two curriculum rounds, each KL-anchored to the previous checkpoint (Table~\ref{tab:geom-hparams}). As in Section~\ref{sec:natoms}, we include an occurrence-bucketed canonical-SMILES diversity wrapper.
    
    \insight{2}{A simple chemical validity reward can improve 3D molecular quality while preserving the pretrained size distribution and diversity.}
    
    \paragraph{Results.}\looseness -1 RL-steering successfully increases the rewarded strict-validity rate from $93.1\%$ to $98.2\%$, as well as the broader RDKit-sanitizable validity ($96.3\% \rightarrow 99.2\%$). PoseBusters validity, despite not being optimized directly through the reward, rises from $90.6\%$ to $94.2\%$, matching the GEOM-Drugs training set itself ($0.94$). Similarly PoseCheck \citep{harris2023posecheck} strain energy falls from $16.6\pm0.4$ to $13.4\pm0.5$~kcal/mol. Details on the geometric PoseBusters checks are in Appendix Table~\ref{tab:pb-checks}.

    \begin{table}[t]
    \centering
    \caption{GEOM-Drugs. Literature numbers from \citet{vonessen2026tabasco};
    ours are mean over 3 seeds $\times$ 1000 molecules. Strain is aggregated
    as the median, matching their protocol.}
    \label{tab:geom_main_tab}
    \setlength{\tabcolsep}{4pt}
    \begin{tabular}{lcccccc}
\toprule
Method & \#Params & Validity $\uparrow$ & Novelty $\uparrow$ & Diversity $\uparrow$ & \textsc{PoseBusters} $\uparrow$ & Strain $\downarrow$ \\
\midrule
TABASCO-spicy         & 59M   & 0.97 & 0.90 & 0.89 & 0.92 & 15.07 \\
\quad + guidance      & 59M   & 0.97 & 0.92 & 0.89 & 0.94 & 19.23 \\
\midrule
Morph (base)          & 40.8M & 0.96 & 0.99 & 0.88 & 0.91 & 16.61 \\
Morph + TFPO          & 40.8M & \textbf{0.99} & \textbf{0.99} & 0.88 & \textbf{0.94} & \textbf{13.38} \\
\bottomrule
\end{tabular}
    \end{table}
    \begin{figure}[t]
        \centering
        \includegraphics[width=\linewidth]{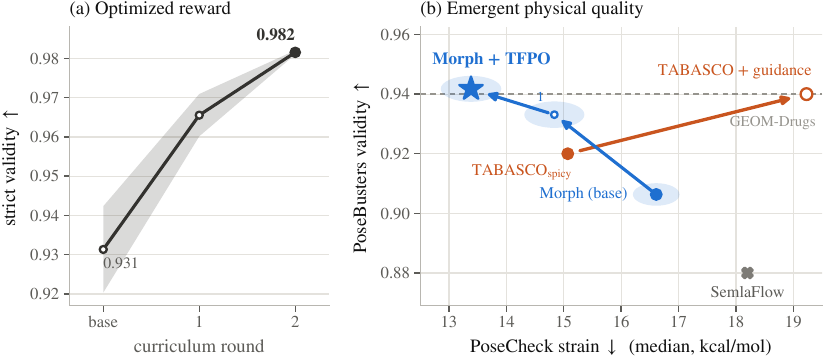}
        \caption{\textbf{Validity optimization induces emergent physical quality.} \textbf{(a)} Strict validity, the optimized RL reward, across two GEOM curriculum rounds (base = pretrained Morph). \textbf{(b)} The corresponding curriculum in the PoseBusters--PoseCheck strain plane. Morph points are means over 3 training seeds; bands and shaded regions indicate $\pm1$ std. Literature points comprise TABASCO variants and baselines re-evaluated by \citet{vonessen2026tabasco}; lower-performing methods outside the axis ranges are omitted for readability. The dashed line marks the GEOM-Drugs PoseBusters level.}
        \label{fig:geom-curriculum-quality}
    \end{figure}

\paragraph{Comparison to test-time guidance.}
\looseness -1 Figure~\ref{fig:geom-curriculum-quality} places the curriculum trajectory on the PoseBusters-strain plane against TABASCO~\citep{vonessen2026tabasco}, a strong baseline for physical validity, and its distance-bounds guidance. Both methods reach the $0.94$ reference-data level. While TABASCO's guidance is a per-sample correction, raising PoseBusters by $0.02$ at a $7\times$ increase in sampling cost and converging to higher strain ($15.07\rightarrow19.23$), our reward fine-tuning is amortized and delivers a larger $+0.035$ PoseBusters gain and moves strain in the opposite direction ($16.61\rightarrow13.38$). Therefore guidance satisfies a distance constraint at the price of strain, whereas validity RL improves both.

\paragraph{Distributional fidelity.} The gains are accompanied by minimal change in molecular coverage. Uniqueness remains at $100\%$, novelty is unchanged ($99.7\%\rightarrow99.6\%$), and mean pairwise ECFP6 Tanimoto distance is flat ($0.884\rightarrow0.884$). Mean molecule size falls slightly, from $45.4$ to $42.8$ atoms, raising the atom-count KL to GEOM from $0.053$ to $0.106$ (Appendix Fig.~\ref{fig:geom-atomcount}); atom-, bond- and charge-type distributions are unchanged. 

\subsection{Adaptive-Size Pocket-Conditioned Ligand Generation}
\label{sec:pocket}

We finally investigate whether learning dimension-changing decisions can benefit a downstream design objective by allowing molecular size to adapt to the target.

We study TFPO in the setting of pocket-conditioned ligand generation. Given a protein pocket, the model generates a ligand and its 3D pose while balancing binding affinity, drug-likeness, synthesizability, and geometric validity. Existing pocket-conditioned generators such as DiffSBDD~\citep{schneuing2024diffsbdd} and
MolPilot~\citep{qiu2025piloting}, as well as  DePPA~\citep{xue2026deppa} which similarly fine-tunes a pocket-conditioned diffusion model with reinforcement learning, sample the ligand atom count before denoising and hold it fixed throughout the trajectory. Morph instead allows the per-pocket reward optimization to adapt ligand size to the target.

\paragraph{Setup.} We pretrain a pocket-conditional Morph model on CrossDocked2020~\citep{francoeur2020crossdocked} and evaluate on the standard $100$-pocket test split. Unlike Section~\ref{sec:geom-validity}, we perform per-pocket test-time optimization and run a fixed number of TFPO updates against each target. To isolate the contribution of structural policy
optimization, we compare full TFPO against the A2 reference insertion/deletion
rate ablations. Following DePPA, we map property ranks within each gated rollout group to standard-normal quantiles and combine them into a weighted reward combining size-normalized affinity, QED, SA, geometry, and diversity. 

Unless stated, all TFPO experiments use a PoseBusters geometry reward gate. For comparison with DePPA, which does not reward molecular geometry, we additionally evaluate TFPO without it, examining the affinity--geometry trade-off. We report Vina Score on generated poses and PoseBusters validity using the metric definitions of MolPilot~\citep{qiu2025piloting}; details are in Appendix \ref{app:pocket-protocol}.

\insight{3}{
Learning insertion and deletion decisions improves binding affinity, with ligand size adapting to the protein pockets.
}

\paragraph{Results.}
\looseness -1 TFPO improves Vina Score from $-5.72$ to $-7.40 \pm 0.05$~kcal/mol, while
increasing QED ($0.55 \rightarrow 0.60$), SA ($0.71 \rightarrow 0.82$), and diversity ($0.726 \rightarrow 0.754$). The structural ablations isolate an additional contribution beyond ordinary molecular RL: A2 reaches a Vina Score of $-6.80$ compared with $-7.40$ for full TFPO. Thus, directly scoring structural decisions and allowing insertion/deletion
rates to adapt contribute to affinity optimization
even without an explicit cardinality reward.

For a more direct comparison with DePPA, we remove the PoseBusters geometry gate. Under this setting, TFPO further improves
Vina Score to $-8.85 \pm 0.09$, surpassing DePPA
($-8.50$), while matching or improving their conformational
quality (median strain energy $199$ vs.\ $299$ and
redocking RMSD $<2$\,\AA{} in $51.3\%$ vs.\ $51.8\%$
of cases). Although PoseBusters validity decreases
from $0.88$ to $0.61$, the gated configuration
achieves substantially lower strain energy
(median $53.0$), illustrating the affinity--geometry
trade-off. Detailed results are provided in Appendix~G.
\begin{table}[t]
\centering
\caption{\textbf{Pocket-conditioned ligand generation on CrossDocked2020}, $100$ test pockets $\times$ $100$ ligands. TFPO results are averaged over 3 training seeds. Structural policy optimization improves binding affinity beyond the ablations, while removing the geometry gate surpasses DePPA in affinity. Baselines from \citet{xue2026deppa}: AliDiff \citep{gu2024alidiff}, MolJO \citep{qiu2025moljo}.}
\label{tab:pocket}
\small
\setlength{\tabcolsep}{3pt}

\begin{tabular}{lcccccccc}
\toprule
& Vina Score $\downarrow$ & Vina Min $\downarrow$
& QED $\uparrow$ & SA $\uparrow$
& Div $\uparrow$ & Size
& Complete $\uparrow$ & PB-Valid $\uparrow$ \\
\midrule
Reference ligands
& $-6.36$ & $-6.71$ & 0.48 & 0.73
& --- & 22.8 & 1.000 & 0.950 \\
\midrule
\multicolumn{9}{l}{\emph{Generative --- Amortized pocket-conditioned generation}}\\

DiffSBDD
& $-1.44$ & $-4.52$ & 0.47 & 0.58
& 0.73 & 24.4 & 0.932 & 0.376 \\

MolPilot
& $-6.88$ & $-7.23$ & 0.56 & 0.74
& 0.69 & 22.6 & \textbf{0.979} & \textbf{0.959} \\

Morph (base)
& $-5.72$ & $-6.83$
& 0.55 & 0.71
& 0.73 & 22.8
& 0.974 & 0.81 \\

\midrule
\multicolumn{9}{l}{\emph{Optimization --- Per-pocket reward optimization}}\\

AliDiff
& $-7.07$ & $-8.09$
& 0.50 & 0.57
& 0.73 & 24.4
& 0.926 & --- \\

MolJO
& $-7.52$ & $-8.33$
& 0.56 & 0.78
& 0.66 & 22.8
& 0.973 & --- \\

DePPA
& $-8.50$ & $-8.91$
& 0.57 & 0.69
& \textbf{0.78} & 21.2
& 0.953 & --- \\

\midrule

TFPO, A2 ref. rates
& $-6.80$ & $-7.72$
& \textbf{0.61} & \textbf{0.82}
& 0.77 & 19.7
& 0.975 & 0.88 \\

TFPO, gate ON
& $-7.40$ & $-8.28$
& 0.60 & \textbf{0.82}
& 0.75 & 20.6
& 0.978 & 0.88 \\

TFPO, gate OFF
& $\mathbf{-8.85}$ & $\mathbf{-9.65}$
& 0.57 & 0.73
& 0.71 & 23.4
& 0.950 & 0.61 \\

\bottomrule
\end{tabular}
\end{table}
\begin{figure}[t]
  \centering
  \begin{subfigure}[t]{0.485\textwidth}
    \centering
    \includegraphics{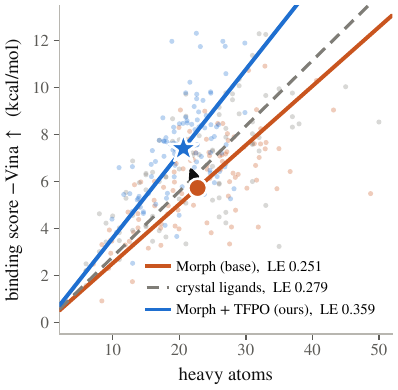}
    \caption{Rays show aggregate ligand efficiency (LE), $-\overline{\mathrm{Vina}}/\overline{\mathrm{HAC}}$ where HAC denotes heavy-atom count. Small points are per-pocket means and large markers are pooled ligand means.}
    \label{fig:pocket-le}
  \end{subfigure}
  \hfill
  \begin{subfigure}[t]{0.485\textwidth}
    \centering
    \includegraphics{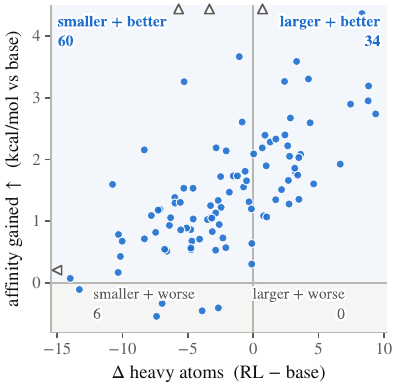}
    \caption{Change in per-pocket mean heavy-atom count against affinity gained over the base generator, all $100$ pockets. Four pockets fall outside the plotted range and are clipped to the nearest edge as hollow triangles.}
    \label{fig:pocket-quadrant}
  \end{subfigure}
  \caption{\textbf{Binding affinity and ligand size after fine-tuning.}
    (\subref{fig:pocket-le})~The fine-tuned policy moves up and to the left: more binding from fewer atoms. (\subref{fig:pocket-quadrant})~It gains affinity as ligand size shifts in both directions.}
  \label{fig:pocket-size}
\end{figure}

\paragraph{Ligand size adaptation across pockets.}
While rewarding raw Vina encourages ligand growth, our size-normalized affinity reward instead encourages binding efficiency (Figure~\ref{fig:pocket-le}). Affinity improves in $94/100$ pockets, with mean Vina Score improving by $1.68$~kcal/mol while mean ligand size decreases from $22.8$ to $20.6$ heavy atoms. The policy adapts size bidirectionally, growing ligands in $34$ pockets and shrinking them in $66$ (Figure~\ref{fig:pocket-quadrant}), improving
affinity in both directions.

\section{Related Work}
\label{sec:background}

\paragraph{Multimodal and trans-dimensional generators.} Multimodal molecular generators couple continuous coordinates with discrete attributes, for example through coordinate flows and CTMCs over atom and bond types \citep{campbell2024generative,dunn2026flowmol3}. Separately, trans-dimensional generative models allow cardinality to change during sampling through operations such as insertion, deletion, or splitting \citep{campbell2023transdimensional,havasi2025editflows,nordlinder2025branching}. Morph \citep{franke2026generative} combines these two directions, coupling coordinate flow, discrete graph edits, and insertion-deletion jumps over variable-size 3D molecular graphs. We give a more detailed comparison of these generators under the parameterized-action-space formalism in Appendix~\ref{app:generators}.

\paragraph{Reward-guided steering.} Policy-gradient methods have been used to fine-tune continuous diffusion and flow models \citep{black2024training,liu2025flowgrpo,zhang2025reinflow}, as well as discrete CTMC and graph generators \citep{zekri2025sepo,wang2026d2,zhu2026graphgrpo}. Existing approaches largely operate at fixed cardinality. In Graph-GRPO \citep{zhu2026graphgrpo}, graph size is sampled before denoising and remains fixed within a trajectory; an adaptive prior can reweight sizes across rollouts, but size is not itself a scored policy decision. Fixed-dimensional multimodal generators have been steered using guidance or preference optimization \citep{lin2025tfgflow,huang2025molform}. A2D2 \citep{tang2026a2d2} addresses variable-length discrete diffusion, but uses trajectory weighting rather than a per-step action density, and inserted positions are initially masked rather than generated jointly with their content. Our setting instead requires scoring decisions that change dimensionality and determine the continuous and discrete variables in the resulting action.

\section{Limitations \& Further Work}

\paragraph{Scaling to broader discovery objectives.} As with reward-guided fine-tuning more generally, the effectiveness of TFPO depends on the capabilities
of the pretrained generator and its ability to sample informative candidates. While our QM9 experiment demonstrates substantial cardinality extrapolation, scaling TFPO to stronger pretrained generators and
more complex chemical objectives could enable broader out-of-distribution molecular discovery.
Applying and extending our formulation to other trans-dimensional generators is another promising direction.

\paragraph{Learning and computational efficiency.}
Credit assignment from terminal rewards and the cost of long generative trajectories and expensive reward oracles are shared challenges of reward-guided
generative modeling. While our ablations demonstrate effective credit assignment to dimension-changing decisions, learned
critics and intermediate reward shaping could provide finer-grained supervision. Moreover, we show in our pocket-conditioned experiments that scoring insertion/deletion decisions introduces negligible computational overhead. Promising directions for scaling reward-guided molecular design could therefore come from reducing trajectory length through few-step modeling approaches and amortizing optimization across targets.

\section{Conclusion}

We introduced Transdimensional Flow Policy Optimization (TFPO), a framework for applying policy-gradient fine-tuning to flexible-size geometric generators. By formulating structural
decisions as part of a parameterized action space, we derive a per-step policy density that jointly scores changes in cardinality and molecular content in Morph. Controlled ablations show that directly optimizing insertion and deletion decisions enables substantially stronger cardinality extrapolation
on QM9 and improves pocket-conditioned binding
affinity even without an explicit size reward.
Complementary experiments on GEOM-Drugs demonstrate
effective sparse-reward validity optimization.
Together, these findings establish structural
policy optimization as a practical mechanism
for steering molecular size jointly with geometry
and chemical composition, rather than fixing
cardinality before generation.

\section{Acknowledgements}

This publication was created as part of NCCR Catalysis (grant numbers 180544 and 225147), a National Centre of Competence in Research funded by the Swiss National Science Foundation. A.G. acknowledges financial support from the Zeno Karl Schindler Foundation through its Master Thesis Grant.

\newpage

\subsection*{AI use statement}

In this work, generative AI was used for providing feedback on research framing and methodology as well as implementing certain methods and experiments through code. All AI-assisted work was reviewed and checked and  we take responsibility for the final content of this work, including text, claims or artifacts produced with the aid of generative AI.

\bibliography{iclr2027_conference}

@inproceedings{black2024training,
  title     = {Training Diffusion Models with Reinforcement Learning},
  author    = {Black, Kevin and Janner, Michael and Du, Yilun and Kostrikov, Ilya and Levine, Sergey},
  booktitle = {International Conference on Learning Representations (ICLR)},
  year      = {2024},
  url       = {https://arxiv.org/abs/2305.13301}
}

@inproceedings{liu2025flowgrpo,
  title     = {Flow-{GRPO}: Training Flow Matching Models via Online {RL}},
  author    = {Liu, Jie and Liu, Gongye and Liang, Jiajun and Li, Yangguang and Liu, Jiaheng and Wang, Xintao and Wan, Pengfei and Zhang, Di and Ouyang, Wanli},
  booktitle = {Advances in Neural Information Processing Systems 38 (NeurIPS 2025)},
  volume    = {38},
  year      = {2025},
  url       = {https://arxiv.org/abs/2505.05470}
}

@inproceedings{zhang2025reinflow,
  title     = {{ReinFlow}: Fine-tuning Flow Matching Policy with Online Reinforcement Learning},
  author    = {Zhang, Tonghe and Yu, Chao and Su, Sichang and Wang, Yu},
  booktitle = {Advances in Neural Information Processing Systems 38 (NeurIPS 2025)},
  volume    = {38},
  year      = {2025},
  note      = {arXiv:2505.22094},
  url       = {https://arxiv.org/abs/2505.22094},
  doi       = {10.48550/arXiv.2505.22094}
}

@InProceedings{campbell2024generative,
  title     = {Generative Flows on Discrete State-Spaces: Enabling Multimodal Flows with Applications to Protein Co-Design},
  author    = {Campbell, Andrew and Yim, Jason and Barzilay, Regina and Rainforth, Tom and Jaakkola, Tommi},
  booktitle = {Proceedings of the 41st International Conference on Machine Learning},
  pages     = {5453--5512},
  year      = {2024},
  editor    = {Salakhutdinov, Ruslan and Kolter, Zico and Heller, Katherine and Weller, Adrian and Oliver, Nuria and Scarlett, Jonathan and Berkenkamp, Felix},
  volume    = {235},
  series    = {Proceedings of Machine Learning Research},
  month     = {21--27 Jul},
  publisher = {PMLR},
  url       = {https://proceedings.mlr.press/v235/campbell24a.html}
}

@inproceedings{holderrieth2025generator,
  title     = {Generator Matching: Generative Modeling with Arbitrary {M}arkov Processes},
  author    = {Holderrieth, Peter and Havasi, Marton and Yim, Jason and Shaul, Neta and Gat, Itai and Jaakkola, Tommi and Karrer, Brian and Chen, Ricky T. Q. and Lipman, Yaron},
  booktitle = {International Conference on Learning Representations (ICLR)},
  year      = {2025},
  url       = {https://arxiv.org/abs/2410.20587}
}

@article{dunn2026flowmol3,
  title     = {{FlowMol3}: flow matching for {3D} \textit{de novo} small-molecule generation},
  author    = {Dunn, Ian and Koes, David R.},
  journal   = {Digital Discovery},
  volume    = {5},
  number    = {5},
  pages     = {2052--2066},
  year      = {2026},
  doi       = {10.1039/D5DD00363F},
  url       = {https://doi.org/10.1039/D5DD00363F},
  publisher = {Royal Society of Chemistry}
}

@inproceedings{havasi2025editflows,
  title     = {Edit Flows: Variable Length Discrete Flow Matching with Sequence-Level Edit Operations},
  author    = {Havasi, Marton and Karrer, Brian and Gat, Itai and Chen, Ricky T. Q.},
  booktitle = {Advances in Neural Information Processing Systems 38 (NeurIPS 2025)},
  volume    = {38},
  year      = {2025}
}

@inproceedings{zhu2026graphgrpo,
  title     = {{Graph-GRPO}: Training Graph Flow Models with Reinforcement Learning},
  author    = {Zhu, Baoheng and Bo, Deyu and Zhang, Delvin Ce and Wang, Xiao},
  booktitle = {Proceedings of the 43rd International Conference on Machine Learning},
  series    = {Proceedings of Machine Learning Research},
  volume    = {306},
  publisher = {PMLR},
  year      = {2026},
  url       = {https://arxiv.org/abs/2603.10395}
}

@inproceedings{franke2026generative,
  title     = {Generative Molecular Morphing for Flexible-Size Design via Unbalanced Optimal Transport},
  author    = {Franke, Malte and Schmid, Stefan P. and Ivkovi{\'c}, {\v Z}arko and Jorner, Kjell and Krause, Andreas},
  booktitle = {Advances in Neural Information Processing Systems 39 (NeurIPS 2026)},
  volume    = {39},
  year      = {2026},
  note      = {arXiv:2606.07239},
  url       = {https://arxiv.org/abs/2606.07239}
}

@inproceedings{lin2025tfgflow,
  title     = {{TFG-Flow}: Training-free Guidance in Multimodal Generative Flow},
  author    = {Lin, Haowei and Li, Shanda and Ye, Haotian and Yang, Yiming and Ermon, Stefano and Liang, Yitao and Ma, Jianzhu},
  booktitle = {The Thirteenth International Conference on Learning Representations},
  year      = {2025},
  url       = {https://openreview.net/forum?id=GK5ni7tIHp}
}

@inproceedings{huang2025molform,
  title     = {{MolFORM}: Multi-modal Flow Matching for Structure-Based Drug Design},
  author    = {Huang, Jie and Zhang, Daiheng},
  booktitle = {2nd Generative {AI} for Biology Workshop at the 42nd International Conference on Machine Learning},
  year      = {2025},
  url       = {https://openreview.net/forum?id=kylXbRzdD6}
}

@article{tang2026a2d2,
  title   = {{A2D2}: Fine-Tuning Any-Length Discrete Diffusion for Adaptive Decoding},
  author  = {Tang, Sophia and Zhu, Yuchen and Tao, Molei and Chatterjee, Pranam},
  journal = {arXiv preprint arXiv:2606.13565},
  year    = {2026},
  url     = {https://arxiv.org/abs/2606.13565}
}

@inproceedings{zekri2025sepo,
  title     = {Fine-Tuning Discrete Diffusion Models with Policy Gradient Methods},
  author    = {Zekri, Oussama and Boull{\'e}, Nicolas},
  booktitle = {Advances in Neural Information Processing Systems 38 (NeurIPS 2025)},
  volume    = {38},
  year      = {2025},
  note      = {arXiv:2502.01384},
  url       = {https://arxiv.org/abs/2502.01384}
}

@inproceedings{zhao2025d1,
  title     = {{d1}: Scaling Reasoning in Diffusion Large Language Models via Reinforcement Learning},
  author    = {Zhao, Siyan and Gupta, Devaansh and Zheng, Qinqing and Grover, Aditya},
  booktitle = {Advances in Neural Information Processing Systems 38 (NeurIPS 2025)},
  volume    = {38},
  pages     = {56729--56762},
  year      = {2025},
  doi       = {10.52202/085713-1898}
}

@inproceedings{masson2016reinforcement,
  author    = {Masson, Warwick and Ranchod, Pravesh and Konidaris, George},
  title     = {Reinforcement Learning with Parameterized Actions},
  booktitle = {Proceedings of the Thirtieth AAAI Conference on Artificial Intelligence},
  pages     = {1934--1940},
  publisher = {AAAI Press},
  year      = {2016},
  doi       = {10.1609/aaai.v30i1.10226},
  url       = {https://doi.org/10.1609/aaai.v30i1.10226}
}

@inproceedings{hausknecht2016deep,
  author    = {Hausknecht, Matthew and Stone, Peter},
  title     = {Deep Reinforcement Learning in Parameterized Action Space},
  booktitle = {Proceedings of the International Conference on Learning Representations (ICLR)},
  address   = {San Juan, Puerto Rico},
  month     = may,
  year      = {2016},
  url       = {https://arxiv.org/abs/1511.04143}
}

@inproceedings{eisenach2019marginal,
  author    = {Eisenach, Carson and Yang, Haichuan and Liu, Ji and Liu, Han},
  title     = {Marginal Policy Gradients: A Unified Family of Estimators for Bounded Action Spaces with Applications},
  booktitle = {Proceedings of the 7th International Conference on Learning Representations (ICLR)},
  address   = {New Orleans, LA, USA},
  month     = may,
  year      = {2019},
  publisher = {OpenReview.net},
  url       = {https://openreview.net/forum?id=HkgqFiAcFm}
}

@article{shao2024deepseekmath,
  title   = {{DeepSeekMath}: Pushing the Limits of Mathematical Reasoning in Open Language Models},
  author  = {Shao, Zhihong and Wang, Peiyi and Zhu, Qihao and Xu, Runxin and Song, Junxiao and Bi, Xiao and Zhang, Haowei and Zhang, Mingchuan and Li, Y. K. and Wu, Y. and Guo, Daya},
  journal = {arXiv preprint arXiv:2402.03300},
  year    = {2024},
  url     = {https://arxiv.org/abs/2402.03300},
  doi     = {10.48550/arXiv.2402.03300}
}

@misc{schulman2020kl,
  author       = {Schulman, John},
  title        = {Approximating {KL} Divergence},
  year         = {2020},
  howpublished = {\url{http://joschu.net/blog/kl-approx.html}}
}

@article{ramakrishnan2014qm9,
  author  = {Ramakrishnan, Raghunathan and Dral, Pavlo O. and Rupp, Matthias and von Lilienfeld, O. Anatole},
  title   = {Quantum Chemistry Structures and Properties of 134 Kilo Molecules},
  journal = {Scientific Data},
  year    = {2014},
  volume  = {1},
  number  = {1},
  pages   = {140022},
  doi     = {10.1038/sdata.2014.22}
}

@article{loeffler2024reinvent,
  author    = {Loeffler, Hannes H. and He, Jiazhen and Tibo, Alessandro and Janet, Jon Paul and Voronov, Alexey and Mervin, Lewis H. and Engkvist, Ola},
  title     = {Reinvent 4: Modern {AI}--driven generative molecule design},
  journal   = {Journal of Cheminformatics},
  year      = {2024},
  volume    = {16},
  number    = {1},
  pages     = {20},
  doi       = {10.1186/s13321-024-00812-5},
  url       = {https://doi.org/10.1186/s13321-024-00812-5},
  publisher = {Springer Nature}
}

@article{axelrod2022geom,
  author  = {Axelrod, Simon and G{\'o}mez-Bombarelli, Rafael},
  title   = {{GEOM}, energy-annotated molecular conformations for property prediction and molecular generation},
  journal = {Scientific Data},
  volume  = {9},
  number  = {1},
  pages   = {185},
  year    = {2022},
  doi     = {10.1038/s41597-022-01288-4},
  url     = {https://doi.org/10.1038/s41597-022-01288-4}
}

@article{vonessen2026tabasco,
  title   = {{TABASCO}: A Fast, Simplified Model for Molecular Generation with Improved Physical Quality},
  author  = {Vonessen, Carlos and Harris, Charles and Cretu, Miruna and Li{\`o}, Pietro},
  journal = {Transactions on Machine Learning Research},
  issn    = {2835-8856},
  year    = {2026},
  url     = {https://openreview.net/forum?id=Kg6CSrbXl4}
}

@inproceedings{harris2023posecheck,
  title     = {{PoseCheck}: Generative Models for {3D} Structure-based Drug Design Produce Unrealistic Poses},
  author    = {Harris, Charles and Didi, Kieran and Jamasb, Arian R. and Joshi, Chaitanya K. and Mathis, Simon V. and Li{\`o}, Pietro and Blundell, Tom L.},
  booktitle = {Machine Learning for Structural Biology Workshop at NeurIPS 2023},
  year      = {2023},
  url       = {https://www.mlsb.io/papers_2023/PoseCheck_Generative_Models_for_3D_Structure-based_Drug_Design_Produce_Unrealistic_Poses.pdf}
}

@inproceedings{campbell2023transdimensional,
  title     = {Trans-Dimensional Generative Modeling via Jump Diffusion Models},
  author    = {Andrew Campbell and William Harvey and Christian Weilbach and
               Valentin De Bortoli and Tom Rainforth and Arnaud Doucet},
  booktitle = {Advances in Neural Information Processing Systems 36 (NeurIPS 2023)},
  volume    = {36},
  year      = {2023},
  url       = {https://arxiv.org/abs/2305.16261}
}

@inproceedings{wang2026d2,
  title     = {{d2}: Improving Reasoning in Diffusion Language Models via
               Trajectory Likelihood Estimation},
  author    = {Wang, Guanghan and Turok, Gilad and Schiff, Yair and
               Arriola, Marianne and Kuleshov, Volodymyr},
  booktitle = {Proceedings of the 43rd International Conference on Machine Learning},
  series    = {Proceedings of Machine Learning Research},
  volume    = {306},
  publisher = {PMLR},
  year      = {2026},
  url       = {https://arxiv.org/abs/2509.21474}
}

@inproceedings{nordlinder2025branching,
  title     = {Branching Flows: Discrete, Continuous, and Manifold Flow Matching with Splits and Deletions},
  author    = {Billera, Lukas and Nordlinder, Hedwig Nora and Ryder, Jack Collier and Oresten, Anton and St{\aa}lmarck, Aron and Bj{\"o}rk, Theodor Mosetti and Murrell, Ben},
  booktitle = {Advances in Neural Information Processing Systems 39 (NeurIPS 2026)},
  volume    = {39},
  year      = {2026},
  note      = {arXiv:2511.09465},
  url       = {https://arxiv.org/abs/2511.09465}
}

@article{buttenschoen2024posebusters,
  title     = {{PoseBusters}: {AI-based} Docking Methods Fail to Generate
               Physically Valid Poses or Generalise to Novel Sequences},
  author    = {Buttenschoen, Martin and Morris, Garrett M. and Deane, Charlotte M.},
  journal   = {Chemical Science},
  year      = {2024},
  volume    = {15},
  number    = {9},
  pages     = {3130--3139},
  publisher = {Royal Society of Chemistry},
  doi       = {10.1039/D3SC04185A},
  url       = {https://doi.org/10.1039/D3SC04185A}
}

@inproceedings{irwin2025semlaflow,
  title     = {{SemlaFlow} -- Efficient {3D} Molecular Generation with
               Latent Attention and Equivariant Flow Matching},
  author    = {Irwin, Ross and Tibo, Alessandro and Janet, Jon Paul
               and Olsson, Simon},
  booktitle = {Proceedings of the 28th International Conference on
               Artificial Intelligence and Statistics},
  pages     = {3772--3780},
  year      = {2025},
  editor    = {Li, Yingzhen and Mandt, Stephan and Agrawal, Shipra
               and Khan, Emtiyaz},
  volume    = {258},
  series    = {Proceedings of Machine Learning Research},
  publisher = {PMLR},
  url       = {https://proceedings.mlr.press/v258/irwin25a.html}
}

@article{francoeur2020crossdocked,
  title   = {Three-Dimensional Convolutional Neural Networks and a
             Cross-Docked Data Set for Structure-Based Drug Design},
  author  = {Francoeur, Paul G. and Masuda, Tomohide and Sunseri, Jocelyn
             and Jia, Andrew and Iovanisci, Richard B. and Snyder, Ian
             and Koes, David R.},
  journal = {Journal of Chemical Information and Modeling},
  volume  = {60},
  number  = {9},
  pages   = {4200--4215},
  year    = {2020},
  month   = sep,
  doi     = {10.1021/acs.jcim.0c00411},
  url     = {https://doi.org/10.1021/acs.jcim.0c00411},
  pmid    = {32865404}
}

@inproceedings{qu2024molcraft,
  title     = {{MolCRAFT}: Structure-Based Drug Design in Continuous Parameter Space},
  author    = {Qu, Yanru and Qiu, Keyue and Song, Yuxuan and Gong, Jingjing and
               Han, Jiawei and Zheng, Mingyue and Zhou, Hao and Ma, Wei-Ying},
  booktitle = {International Conference on Machine Learning (ICML)},
  year      = {2024},
}

@article{xue2026deppa,
  title   = {Fine-tuning Pocket-Aware Diffusion Models via Denoising Policy Optimization},
  author  = {Xue, Yuan and Kudenko, Daniel and Khosla, Megha},
  journal = {Transactions on Machine Learning Research},
  issn    = {2835-8856},
  year    = {2026},
  note    = {arXiv:2605.17693},
  url     = {https://openreview.net/forum?id=5sjQt9I2mt}
}

@article{eberhardt2021vina,
  title   = {{AutoDock Vina 1.2.0}: New Docking Methods, Expanded Force Field, and {P}ython Bindings},
  author  = {Eberhardt, J{\'e}r{\^o}me and Santos-Martins, Diogo and Tillack, Andreas F. and Forli, Stefano},
  journal = {Journal of Chemical Information and Modeling},
  volume  = {61},
  number  = {8},
  pages   = {3891--3898},
  year    = {2021},
  doi     = {10.1021/acs.jcim.1c00203},
  pmid    = {34278794}
}

@article{schneuing2024diffsbdd,
  title   = {Structure-Based Drug Design with Equivariant Diffusion Models},
  author  = {Schneuing, Arne and Harris, Charles and Du, Yuanqi
             and Didi, Kieran and Jamasb, Arian and Igashov, Ilia
             and Du, Weitao and Gomes, Carla and Blundell, Tom L.
             and Li{\`o}, Pietro and Welling, Max and Bronstein, Michael
             and Correia, Bruno},
  journal = {Nature Computational Science},
  volume  = {4},
  number  = {12},
  pages   = {899--909},
  year    = {2024},
  month   = dec,
  doi     = {10.1038/s43588-024-00737-x},
  url     = {https://doi.org/10.1038/s43588-024-00737-x}
}

@article{shen2024tacogfn,
  title   = {{TacoGFN}: Target-Conditioned {GFlowNet} for
             Structure-Based Drug Design},
  author  = {Shen, Tony and Seo, Seonghwan and Lee, Grayson
             and Pandey, Mohit and Smith, Jason R.
             and Cherkasov, Artem and Kim, Woo Youn and Ester, Martin},
  journal = {Transactions on Machine Learning Research},
  year    = {2024},
  issn    = {2835-8856},
  url     = {https://openreview.net/forum?id=N8cPv95zOU}
}

@InProceedings{qiu2025piloting,
  title     = {Piloting Structure-Based Drug Design via Modality-Specific Optimal Schedule},
  author    = {Qiu, Keyue and Song, Yuxuan and Fan, Zhehuan and Liu, Peidong and Zhang, Zhe and Zheng, Mingyue and Zhou, Hao and Ma, Wei-Ying},
  booktitle = {Proceedings of the 42nd International Conference on Machine Learning},
  pages     = {50619--50644},
  year      = {2025},
  volume    = {267},
  series    = {Proceedings of Machine Learning Research},
  publisher = {PMLR},
  url       = {https://proceedings.mlr.press/v267/qiu25g.html}
}

@article{Wang2026Controllable,
  author    = {Wang, Kunyu and Janet, Jon Paul and Tibo, Alessandro},
  title     = {Controllable molecular generation with fine-tuned flow-matching model},
  journal   = {Communications Chemistry},
  volume    = {9},
  pages     = {291},
  year      = {2026},
  publisher = {Nature Publishing Group},
  doi       = {10.1038/s42004-026-02188-z},
  url       = {https://doi.org/10.1038/s42004-026-02188-z}
}

@inproceedings{gu2024alidiff,
  title     = {Aligning Target-Aware Molecule Diffusion Models with Exact Energy Optimization},
  author    = {Gu, Siyi and Xu, Minkai and Powers, Alexander and Nie, Weili and Geffner, Tomas
               and Kreis, Karsten and Leskovec, Jure and Vahdat, Arash and Ermon, Stefano},
  booktitle = {Advances in Neural Information Processing Systems 37 (NeurIPS 2024)},
  volume    = {37},
  year      = {2024}
}

@inproceedings{qiu2025moljo,
  title     = {Empower Structure-Based Molecule Optimization with Gradient Guided {B}ayesian Flow Networks},
  author    = {Qiu, Keyue and Song, Yuxuan and Yu, Jie and Ma, Hongbo and Cao, Ziyao and Zhang, Zhilong
               and Wu, Yushuai and Zheng, Mingyue and Zhou, Hao and Ma, Wei-Ying},
  booktitle = {Proceedings of the 42nd International Conference on Machine Learning},
  pages     = {50645--50671},
  year      = {2025},
  volume    = {267},
  series    = {Proceedings of Machine Learning Research},
  publisher = {PMLR},
  url       = {https://proceedings.mlr.press/v267/qiu25h.html}
}
\bibliographystyle{iclr2027_conference}

\clearpage
\appendix

\addtocontents{toc}{\protect\setcounter{tocdepth}{2}}

\section*{Appendix}
\tableofcontents

\clearpage
\setlength{\parindent}{0pt}
\setlength{\parskip}{5.5pt}

\setlength{\parindent}{0pt}
\setlength{\parskip}{5.5pt}

\section{Generators in the Common Formalism}
\label{app:generators}

We present here additional details and examples on parameterized-action control problems in the formalism of Section~\ref{sec:policy}, as well as recasting representative generators in this setting. In Table~\ref{tab:param_action_space} we present examples from the literature. In Table~\ref{tab:param_action_space_gen}, we give examples of trans-dimensional generative models who fit the parameterized action setting. For each we give the state space $\mathcal{X}$, the discrete decision element $\gamma\in\Gamma(s)$ of the action and the content variables available under that decision $\mathcal{A}_\gamma(s)$.

\begin{table}[h!]
\centering
\caption{Classical parameterized action spaces}
\label{tab:param_action_space}
\footnotesize
\setlength{\tabcolsep}{5pt}
\begin{tabular}{@{}p{2.4cm}p{1.2cm}p{3.7cm}p{4.2cm}@{}}
\toprule
\textbf{Setting} & $\bm{\mathcal{X}}$ & $\bm{\Gamma(s)}$
& $\bm{\mathcal{A}_\gamma(s)}$ \\
\midrule
HFO
\citep{hausknecht2016deep}
& $\subseteq \mathbb{R}^{58}$
& $\{\textsc{dash},\textsc{turn},\textsc{tackle},\textsc{kick}\}$
& $[0,100]\times[-180,180]$ for \textsc{dash}, \textsc{kick};
  $[-180,180]$ otherwise \\[3pt]
King of Glory
\citep{eisenach2019marginal}
& $\mathbb{R}^{2775}$
& $\{\textsc{noop},\textsc{move},\textsc{attack}, \newline
\textsc{skill1},\textsc{skill2},\textsc{skill3}, \newline
\textsc{recovery}\}$
& $\mathbb{R}^{2}$ for \textsc{move} and \textsc{skill1--3}; \newline singleton otherwise \\
\bottomrule
\end{tabular}
\end{table}

In HFO, $\gamma$ selects one of four high-level actions, with the selected action requiring either a power-direction pair (\textsc{dash}, \textsc{kick}) or only a direction (\textsc{turn}, \textsc{tackle}). In King of Glory, $\gamma$ selects one of seven high-level actions, four of which require a two-dimensional directional parameter while the remaining three have no additional parameter and therefore a singleton content space.

\begin{table}[h!]
\centering
\caption{Trans-dimensional generative models in the parameterized action space formalism. Spaces are written for one integration step of the discretized sampler at a state with $n$ elements.}
\label{tab:param_action_space_gen}
\footnotesize
\setlength{\tabcolsep}{5pt}
\begin{tabular}{@{}p{2.6cm}p{2.2cm}p{3.7cm}p{3.7cm}@{}}
\toprule
\textbf{Setting} & $\bm{\mathcal{X}}$ & $\bm{\Gamma(s)}$
& $\bm{\mathcal{A}_\gamma(s)}$ \\
\midrule
Edit Flows
\citep{havasi2025editflows}
& $\bigsqcup_{n=0}^{N}\mathcal{T}^{n}$
& $\{\noop,\sub,\del\}^{n}\times\{0,1\}^{n}$
& $\mathcal{T}^{\,\#\{\sub\}+\#\{\textsc{ins}\}}$ \\[3pt]
Jump diffusion
\citep{campbell2023transdimensional}
& $\bigsqcup_{n=1}^{N}\{n\}\times\mathbb{R}^{nd}$
& $\{0,1\}$
& $\mathbb{R}^{(n+\gamma)d}
   \times\bigl(\mathbb{R}^{d}\times[n{+}1]\bigr)^{\gamma}$ \\[3pt]
Morph
& ~\eqref{eq:statespace}
& ~\eqref{eq:morph_gamma}
& ~\eqref{eq:action_fibre} \\
\bottomrule
\end{tabular}
\end{table}

In Edit Flows, $\gamma$ specifies the substitution/deletion decision and insertion gate at every current token, and the selected content space contains one vocabulary-valued content variable for every substitution and every firing insertion. In jump diffusion, $\gamma$ specifies whether a new component is inserted; the content space contains the diffusion update of all $n+\gamma$ components and, when $\gamma=1$, additionally the new $d$-dimensional component and its insertion index.

Beyond the examples in Table~\ref{tab:param_action_space_gen}, several neighbouring constructions can also be viewed through this lens. We mention a few informally to illustrate related action structures rather than provide an exhaustive classification.

Fixed-cardinality continuous and discrete denoisers \citep{black2024training,liu2025flowgrpo,zekri2025sepo,zhao2025d1,wang2026d2,zhu2026graphgrpo} do not move between cardinality-indexed state-space components. At the coarsest MDP level, they can be represented by taking $\Gamma(s)$ to be a singleton and the action to be the next iterate, although particular samplers may admit finer action decompositions.

Other trans-dimensional models place the dimension-changing decision and the generation of new content differently. In A2D2 \citep{tang2026a2d2}, insertion adds masked slots whose token values are subsequently resolved by the unmasking process. In Branching Flows \citep{nordlinder2025branching}, a split increases cardinality by duplicating an existing element in place; the two copies are subsequently evolved by the base process, rather than sampling new element content at the split itself.

\newpage

\section{The Morph Trans-Dimensional Jump-Flow Process}
\label{app:jumpflow}

\subsection{Continuous-Time Dynamics}
\label{app:morph_process}
Morph couples a coordinate flow with atom insertion, deletion and substitution, and bond substitution to evolve the indexed, centered graph state $g_t\in\mathcal G$ defined in ~\eqref{eq:statespace}. Within a fixed-cardinality component $\mathcal G_{n_t}$, atom coordinates evolve according to the learned ODE
\begin{equation}
  \frac{\mathrm d x_t}{\mathrm dt}=v_t(g_t),
  \qquad
  v_t:\mathcal G_{n_t}\rightarrow\mathbb R^{n_t\times3}.
\label{eq:morph_coordinate_flow}
\end{equation}
The discrete process comprises atom insertion, atom deletion, atom
substitution, and bond substitution: $
  u_t
  =
  u_t^{\mathrm{ins}}
  +u_t^{\mathrm{del}}
  +u_t^{\mathrm{sub},a}
  +u_t^{\mathrm{sub},e}.
\label{eq:morph_edit_decomposition}
$ The transition rate density for each edit family can be written in terms of sitewise edit rates and conditional edit distributions:
\begin{equation}
  u_t^\alpha(g'\mid g)
  =
  \sum_i
  \lambda_{t,i}^\alpha(g)\,
  Q_{t,i}^\alpha(g'\mid g),
  \qquad
  \lambda_{t,i}^{\alpha}(g)
  =
  \Delta_i^{\alpha}(g)\,
  \frac{\dot{\kappa}_t^\alpha}
       {1-\kappa_t^\alpha}.
\label{eq:ratemark}
\end{equation}
Here, $\lambda_{t,i}^\alpha(g)$ is the rate of an edit of family $\alpha$ at site $i$, and $Q_{t,i}^\alpha(\cdot\mid g)$ is the conditional distribution of the resulting graph given that edit. Under time discretization, the rates determine the edit probabilities, while the conditional distributions specify the sampled edit attributes. These give the policy channels with their discrete-time probabilities and distributions, which are detailed in Appendix~\ref{app:discrete}.

The underlying continuous-time construction and pretraining objective are
unchanged from Morph; we refer to \citet{franke2026generative} and
\citet{holderrieth2025generator} for their full derivation.

\subsection{Policy-Channel Domains}
\label{app:channel_domains}
  
Using the notation of Section~\ref{sec:morph_mdp}, let
$S=S(d)$ be the surviving pre-step atoms and $I=I(z)$ the inserted atoms,
indexed by their spawn sites. Existing-atom pairs are indexed by
$\binom{S}{2}$, insertion-to-existing pairs by $I\times S$, and
insertion-to-insertion pairs by $\binom{I}{2}$. Table~\ref{tab:policy_channels}
gives the scoring domain of every policy channel.

\begin{table}[h]
\centering
\caption{Policy channels and their scoring domains. Edit decisions are scored over their stated domains, conditional edit attributes are scored only when the corresponding edit is selected.}
\resizebox{\textwidth}{!}{%
\label{tab:policy_channels}
\small
\begin{tabular}{@{}llll@{}}
\toprule
\textbf{Channel}
& \textbf{Domain}
& \textbf{Distribution}
& \textbf{Scored when} \\
\midrule

Existing positions
& $S$
& $\mathcal N(\mu_i,\sigma_{\mathrm{explore}}^2I)$
& atom survives \\

Node edit decision $d_i$
& $[n_k]$
& $\mathrm{Cat}(\noop,\sub,\del)$
& every pre-step atom \\

\quad substituted atom type
& $\{i:d_i=\sub\}$
& $\mathrm{Cat}(\bm\pi_{\mathrm{atom}}^i)$
& $d_i=\sub$ \\

Bond substitution decision $b_{ij}$
& $\binom{S}{2}$
& $\mathrm{Bern}(p_{\mathrm{sub},e}^{ij})$
& both endpoints survive \\

\quad substituted bond type
& $\{(i,j)\in\binom{S}{2}:b_{ij}=\sub\}$
& $\mathrm{Cat}(\bm\pi_{\mathrm{edge}}^{ij})$
& $b_{ij}=\sub$ \\

Existing-atom charge
& $S$
& $\mathrm{Cat}(\bm\pi_{\mathrm{charge}}^i)$
& terminal step only \\

Insertion decision $z_i$
& $[n_k]$
& $\mathrm{Bern}(p_{\mathrm{ins}}^i)$
& every pre-step atom \\

Inserted atom
& $I$
& typed GMM over $(x,a)$
& $z_i=1$ \\

Insertion $\to$ existing edge
& $I\times S$
& edge-type mixture
& insertion exists and target survives \\

Insertion $\to$ insertion edge
& $\binom{I}{2}$
& edge-type mixture
& both atoms are inserted \\
\bottomrule
\end{tabular}
}
\end{table}

\section{Discrete Channel Details}
\label{app:discrete}

We give the mapping from Morph's model outputs to the per-step edit probabilities and conditional edit distributions.

\paragraph{Model outputs.}
At each step, the model outputs sitewise rate factors
\[
\Delta_i^{\mathrm{sub},a},\;
\Delta_i^{\del},\;
\Delta_{ij}^{\mathrm{sub},e}\in(0,1),
\qquad
\Delta_i^{\mathrm{ins}}\geq 0,
\]
together with categorical distributions for atom types, charges and bond types
\[
\bm\pi_{\mathrm{atom}}^i\in\simplex^{|\mathsf A|-1},
\qquad
\bm\pi_{\mathrm{charge}}^i\in\simplex^{|\mathsf C|-1},
\qquad
\bm\pi_{\mathrm{edge}}^{ij}\in\simplex^{|\mathsf B|-1}.
\]
The insertion head additionally outputs, for each spawning node $i$, mixture
weights $\bm\pi^i\in\simplex^{K-1}$, means
$\mu_\ell^i\in\mathbb R^3$, scales $\sigma_\ell^i$, and component-wise
atom-type and charge distributions
$p_{\mathrm{atom},\ell}^i$ and $p_{\mathrm{charge},\ell}^i$.
A separate insertion-edge predictor supplies categorical edge-type
distributions for inserted--existing and inserted--inserted pairs.
Charge distributions are produced throughout sampling, but charge draws are
scored only at the terminal step; intermediate values are not observed by the
model and are overwritten.

\paragraph{Edit-probabilities.}
\label{app:rate_scaling}
For an Euler step $\dt$, each edit rate is converted to a per-step
probability by
\begin{equation}
  p^\alpha
  =
  \Delta^\alpha
  \frac{\dot\kappa_t^\alpha}{1-\kappa_t^\alpha}\,\dt,
\label{eq:rate_to_p_app}
\end{equation}
with the appropriate node or edge index understood. Probabilities are clipped
to the valid numerical range before sampling and scoring. Substitution and
deletion compete at each existing atom. Writing
\[
m_i=p_i^{\mathrm{sub}}+p_i^{\del},
\qquad
q_i=\frac{p_i^{\del}}{m_i},
\]
and $\bar m_i$ for the corresponding clipped edit probability, the realised
node decision has distribution
\begin{equation}
  \pi_\theta^{\mathrm{act}}(d_i)
  =
  \bigl(
    1-\bar m_i,\;
    \bar m_i(1-q_i),\;
    \bar m_i q_i
  \bigr),
  \qquad
  d_i\in\{\noop,\sub,\del\}.
\label{eq:3way_app}
\end{equation}
When $d_i=\sub$, the sampled atom type is additionally scored under
$\bm\pi_{\mathrm{atom}}^i$. Existing-edge substitution decisions are Bernoulli with
probability $p_{ij}^{\mathrm{sub},e}$, with the new bond type scored under
$\bm\pi_{\mathrm{edge}}^{ij}$ when the substitution is selected. Insertion decisions are likewise a Bernoulli with probability $p_i^{\mathrm{ins}}$. Every realised edit decision is scored, including no-ops and decisions not to insert. At the terminal step, surviving-atom charges are additionally scored under
$\bm\pi_{\mathrm{charge}}^i$.

\paragraph{Insertions.}
\label{app:insertion}
Conditional on $z_i=1$ at spawning node $i$, the inserted position and atom type are sampled jointly from the typed Gaussian mixture:
\begin{equation}
\begin{aligned}
  \log\pi_\theta^{\mathrm{ins},i}(x,a)
  =
  \logsumexp_\ell \Big[
      \log\pi_\ell^i
      +\log\mathcal N(x\mid\mu_\ell^i,(\sigma_\ell^i)^2I)
      +\log p_{\mathrm{atom},\ell}^i[a]
  \Big].
\end{aligned}
\label{eq:ins_gmm_app}
\end{equation}
At the terminal step, the term
$\log p_{\mathrm{charge},\ell}^i[c]$ is included inside the
$\logsumexp$. The mixture-component label is latent and is therefore
marginalised rather than treated as part of the action.

For each bond involving an inserted atom, the insertion-edge predictor gives a
clean edge-type distribution $\bm\pi_{\mathrm{new}}$. The realised bond type at
time $t+\dt$ is scored under the marginal distribution
\begin{equation}
  \bm p_{\mathrm{new}}
  =
  (1-\kappa_{t+\dt}^{\mathrm{sub},e})\,p_{\mathrm{prior}}^e
  +
  \kappa_{t+\dt}^{\mathrm{sub},e}\,\bm\pi_{\mathrm{new}},
\label{eq:inserted_edge_mix}
\end{equation}
for both inserted--existing and inserted--inserted pairs.
\section{GRPO Objective and Reference Regularization}
\label{app:rl_details}

\paragraph{Reference-policy regularization.} We regularize the policy toward the frozen pretrained model $\pi_{\mathrm{ref}}$ using the non-negative $k_3$ estimator \citep{schulman2020kl}, as in GRPO
\citep{shao2024deepseekmath}. For policy channel $c$ at step $k$ of trajectory $i$, with corresponding log densities $\ell_{\theta,k,c}^i$ and $\ell_{\mathrm{ref},k,c}^i$, define
\begin{equation}
    r_{\mathrm{ref},k,c}^i
    =
    \frac{
        \pi_{\mathrm{ref},c}(a_k^i \mid s_k^i)
    }{
        \pi_{\theta,c}(a_k^i \mid s_k^i)
    }
    =
    \exp\!\left(
        \ell_{\mathrm{ref},k,c}^i
        -
        \ell_{\theta,k,c}^i
    \right),
\end{equation}
and
\begin{equation}
    k_3(r)
    =
    (r-1)-\log r .
\label{eq:k3_penalty}
\end{equation}
The sample-based reference penalty used in ~\eqref{eq:grpo_loss} is
\begin{equation}
    \widehat D_{\mathrm{KL}}
    \!\left(
        \pi_\theta \,\|\, \pi_{\mathrm{ref}}
    \right)
    =
    \frac{1}{B}
    \sum_{i=1}^{B}
    \frac{1}{T}
    \sum_{k=0}^{T-1}
    \sum_{c\in\mathcal{C}_k^i}
    k_3\!\left(r_{\mathrm{ref},k,c}^i\right),
\label{eq:ref_penalty}
\end{equation}
where $\mathcal{C}_k^i$ denotes the policy-density contributions defined for the realized action at that step. Thus, contributions that are absent from the realized action-space component are not included. This keeps the reference regularization well defined when the action dimension varies across steps and trajectories.

\paragraph{Optimization.}
Rollouts are generated once under $\pi_{\mathrm{old}}$ and may be reused for multiple clipped optimization passes. During re-scoring, the realized action $a_k=(\gamma,\eta_k)$ is held fixed while its density is evaluated under the updated policy. The reference policy remains frozen throughout each fine-tuning run.

\section{QM9 Experiment Details}
\label{app:qm9-details}

\subsection{Training Details and Parameters}

\paragraph{Reward.} The reward is the final molecule's total atom count, gated on chemical validity and penalised for repetition. Writing $g_T$ for the terminal graph of a rollout, the base reward is $r_{\mathrm{atoms}}(g_T) = N_{atoms}(g_T)$, the number of nodes, which includes explicit hydrogens since the QM9 vocabulary carries \texttt{H} as its own atom token. 

A validity gate multiplies it by $\mathbf{1}[g_T \text{ is RDKit-valid}]$, where validity requires successful sanitization, a single fragment and no radical electrons, so an invalid molecule scores exactly zero regardless of size. 

Finally we apply the occurrence-bucketed diversity penalty of REINVENT~\citep{loeffler2024reinvent}: each valid molecule is keyed by its canonical SMILES, and a rolling window of the last $W = 50$ batches records how many times each key has been accepted. Within a batch, up to $B_{\max} = 10$ occurrences of a key are accepted; any further occurrence has its reward multiplied by $\rho = 0.5$. The complete per-rollout reward is therefore
\[
r(g_T) \;=\; N_{atoms}(g_T) \cdot \mathbf{1}[\text{valid}] \cdot
\big(\rho\,\mathbf{1}[\text{bucket over-full}] + \mathbf{1}[\text{otherwise}]\big).
\]

\paragraph{Curriculum procedure.} Each curriculum round is a separate TFPO run, and rounds are chained through checkpoint selection. Within a round we track an exponential moving average of the batch mean reward with coefficient $0.9$ and write a checkpoint whenever that average exceeds its own running maximum. We retain the best-EMA snapshot. Round $k+1$ is then initialized from round $k$'s snapshot, and the KL reference is re-anchored to those same weights.

\begin{table}[h!]
\centering
\caption{Hyperparameters for the QM9 atom-count experiment.}
\label{tab:qm9-hparams}
\begin{tabular}{lc}
\toprule
\textbf{Hyperparameter} & \textbf{Value} \\
\midrule
Batch size $B$              & 128 \\
Group size $G$              & 8 \\
Integration steps $T$       & 100 \\
$\sigma_{\mathrm{explore}}$ & 0.05 \\
Learning rate               & $10^{-4}$ \\
Clipped passes $\mu$        & 2 \\
KL coefficient $\beta$      & 0.02 \\
Clip threshold $\epsilon$   & 0.2 \\
Training rounds             & 600 \\
\midrule
Diversity bucketing         & SMILES \\
Maximum bucket size $B_{\max}$ & 10 \\
Bucketing threshold $\rho$  & 0.5 \\
Window size $W$             & 50 \\
Curriculum rounds           & 3 \\
\bottomrule
\end{tabular}
\end{table}

\newpage

\subsection{Results}

\textbf{Baselines \& Ablations}
\begin{itemize}

\item \textbf{A1 --- structural stop-gradient.}
A1 samples from the current policy and uses the full joint importance ratio.
Gradients are stopped through the insertion and deletion rates and through the positions, types, charges, and incident bonds of inserted atoms. Gradients still flow through atom- and bond-substitution decisions and their type predictions, as well as through the coordinate updates and terminal charges
of surviving atoms.

\item \textbf{A2 --- reference insertion/deletion rates.} At every integration step the two dimension-changing rates are read from the frozen pretrained policy, at rollout and at evaluation alike, while the substitution rates and every content head
remain trained. 

\item \textbf{SemlaFlow $+$ size bandit.} SemlaFlow is
fixed-cardinality, so molecule size is chosen before generation instead of
discovered during it: a context-free Beta bandit holds one arm per size,
Thompson sampling draws $n_0$ for each update, the generator produces a batch at
that size, and the drawn arm receives a conjugate update from the batch's mean
reward. The generator is then updated by advantage-weighted flow-matching regression on its own samples. This places size optimisation in an external marginal over $n_0$, against per-step state-conditioned insertion, and so
isolates where credit for cardinality is assigned.

\end{itemize}

\paragraph{Uniqueness, novelty, diversity.} Uniqueness is the fraction of distinct canonical SMILES among molecules convertible to SMILES. Novelty is the fraction of those canonical SMILES absent from the training set. Diversity is the mean pairwise Tanimoto distance ($1 - $ similarity) over ECFP fingerprints with radius $3$ (ECFP6) and $2048$ bits.

\begin{table}[h!]
\centering
\small
\setlength{\tabcolsep}{4pt}
\begin{tabular}{lcccccc}
\toprule
Method & Round & Mean Atoms
& Max & Validity $\uparrow$
& \textsc{PoseBusters} $\uparrow$
& Diversity $\uparrow$ \\
\midrule

Full TFPO
& 1 & $44.4 \pm 2.7$ & 53
& $0.905 \pm 0.033$
& $0.900 \pm 0.038$
& $0.779 \pm 0.027$ \\

& 2 & $59.5 \pm 4.7$ & 71
& $0.871 \pm 0.095$
& $0.859 \pm 0.108$
& $0.739 \pm 0.002$ \\

& 3 & $77.7 \pm 3.8$ & 86
& $0.866 \pm 0.035$
& $0.823 \pm 0.049$
& $0.714 \pm 0.004$ \\

\midrule
A1: structural stop-grad
& 1 & $30.5 \pm 0.1$ & 41
& $0.959 \pm 0.008$
& $0.953 \pm 0.008$
& $0.842 \pm 0.005$ \\

& 2 & $34.4 \pm 3.3$ & 47
& $0.971 \pm 0.009$
& $0.968 \pm 0.008$
& $0.834 \pm 0.013$ \\

& 3 & $36.8 \pm 4.3$ & 50
& $0.976 \pm 0.004$
& $0.974 \pm 0.005$
& $0.821 \pm 0.028$ \\

\midrule
A2: reference ins/del rates
& 1 & $28.5 \pm 0.2$ & 35
& $0.929 \pm 0.028$
& $0.919 \pm 0.030$
& $0.851 \pm 0.001$ \\

& 2 & $30.3 \pm 1.6$ & 39
& $0.952 \pm 0.013$
& $0.945 \pm 0.015$
& $0.844 \pm 0.006$ \\

& 3 & $31.5 \pm 1.8$ & 41
& $0.952 \pm 0.018$
& $0.947 \pm 0.018$
& $0.842 \pm 0.002$ \\

\midrule
SemlaFlow + size bandit
& 1 & $28.5 \pm 2.8$ & 41
& $0.932 \pm 0.016$
& $0.824 \pm 0.152$
& $0.838 \pm 0.006$ \\

& 2 & $14.9 \pm 1.7$ & 22
& $0.004 \pm 0.004$
& 0.000
& $0.862 \pm 0.022$ \\

& 3 & $13.4 \pm 2.4$ & 21
& $0.001 \pm 0.001$
& 0.000
& $0.708 \pm 0.073$ \\

\bottomrule
\end{tabular}

\caption{\textbf{QM9 cardinality extrapolation
and structural policy ablations.}
Results across three curriculum rounds, reported as
mean $\pm$ standard deviation over three independent
training seeds. PoseBusters is evaluated on raw
generated coordinates without force-field relaxation.
A1 and A2 use the same Morph backbone as full TFPO;
SemlaFlow is a separate fixed-cardinality baseline
with externally optimized size selection.}
\label{tab:qm9-ablation-curriculum}
\end{table}

\subsection{Training Stability and Intermediate Rewards}

Across three independent training seeds, TFPO
exhibits stable cardinality growth, with standard
deviations of $2.7$--$4.7$ atoms across curriculum
rounds. Mean importance-sampling ratios remain close to unity ($0.99989$--$0.99998$), with low PPO clipping fractions ($0.082\%$--$0.420\%$), indicating conservative policy updates.

To investigate intermediate reward shaping, we
measure RDKit validity along the generation trajectory. (Single round-3 policy, 512 trajectories at one sampling seed)
While atom count stabilizes relatively early, chemical validity is resolved much later. In round 3, validity is only $0.098$ at $t=0.88$ and $0.355$ at $t=0.96$, reaching $0.812$ at $t=1$. This suggests that naive
intermediate validity rewards may provide limited
information before molecular chemistry is resolved,
motivating more specialized reward shaping for
partially generated structures.

\paragraph{Exploration-noise sensitivity.}
We evaluate fixed exploration standard deviations
$\sigma_{\mathrm{explore}}\in\{0.01,0.05,0.10\}$,
as well as a linear decay schedule and a learned
variance, on the third QM9 curriculum round.
Table~\ref{tab:qm9-sigma} shows that performance
remains robust across configurations, with the
default $\sigma_{\mathrm{explore}}=0.05$ providing
a favorable trade-off between cardinality growth
and validity.

\begin{table}[htbp]
\centering
\small
\setlength{\tabcolsep}{4pt}
\begin{tabular}{llccccc}
\toprule
$\sigma_{\mathrm{explore}}$
& Schedule
& Mean Atoms
& Max
& Validity $\uparrow$
& Diversity $\uparrow$
& \textsc{PoseBusters} $\uparrow$ \\
\midrule
0.01 & Fixed
& $68.2 \pm 3.0$ & 77
& $0.896 \pm 0.014$
& $0.723 \pm 0.006$
& $0.795 \pm 0.102$ \\

0.05 (ours) & Fixed
& $75.3 \pm 4.3$ & 86
& $0.867 \pm 0.031$
& $0.722 \pm 0.008$
& $0.835 \pm 0.066$ \\

0.10 & Fixed
& $72.1 \pm 5.1$ & 83
& $0.903 \pm 0.046$
& $0.720 \pm 0.004$
& $0.896 \pm 0.040$ \\

0.05 & Linear decay
& $70.2 \pm 5.0$ & 80
& $0.891 \pm 0.027$
& $0.731 \pm 0.009$
& $0.854 \pm 0.068$ \\

Learned & Fixed
& $76.7 \pm 4.0$ & 86
& $0.885 \pm 0.049$
& $0.716 \pm 0.008$
& $0.814 \pm 0.107$ \\
\bottomrule
\end{tabular}
\caption{\textbf{Exploration-noise sensitivity on QM9.}
Results for curriculum round 3, reported as mean
$\pm$ standard deviation over three independent
training seeds. PoseBusters is evaluated on raw
generated coordinates without force-field relaxation. The $\sigma = 0.05$ row is an independent rerun of the main round-3 configuration.}
\label{tab:qm9-sigma}
\end{table}

\newpage

\section{GEOM Experiment Details}
\label{app:geom-details}

\subsection{Hyperparameter Details
}
\begin{table}[h!]
\centering
\caption{Hyperparameters for the GEOM validity experiment.}
\label{tab:geom-hparams}
\begin{tabular}{lc}
\toprule
\textbf{Hyperparameter} & \textbf{Value} \\
\midrule
Batch size $B$              & 160 \\
Group size $G$              & 40 \\
Integration steps $T$       & 100 \\
$\sigma_{\mathrm{explore}}$ & 0.02 \\
Learning rate               & $3 \times 10^{-6}$ \\
Clipped passes $\mu$        & 1 \\
KL coefficient $\beta$      & 0.1 \\
Clip threshold $\epsilon$   & 0.2 \\
Training rounds             & 1400 \\
\midrule
Diversity bucketing         & SMILES \\
Maximum bucket size $B_{\max}$ & 10 \\
Bucketing threshold $\rho$  & 0.5 \\
Window size $W$             & 50 \\
Curriculum rounds           & 2 \\
\bottomrule
\end{tabular}
\end{table}

\subsection{Metrics}

\paragraph{Validity.} Strict validity is the RL reward as defined in Section~\ref{sec:geom-validity}: RDKit sanitisation succeeds on $g_T$, the molecule is a single connected fragment and it carries no radical electrons. RDKit-parseable is sanitisation alone. This is the quantity \citet{vonessen2026tabasco} report as ``Validity'', and is what we use in Table~\ref{tab:geom_main_tab} for comparability.

\paragraph{\textsc{PoseBusters}.} From \citet{buttenschoen2024posebusters}; a molecule passes only if it passes all of them. We report two denominators: \emph{Of generated} divides by all $1000$; \emph{of parseable} divides by the molecules that could be loaded. Per-check rates are given in Table~\ref{tab:pb-checks}.

\paragraph{PoseCheck strain energy.} The metric of \citet{harris2023posecheck}, also used by \citet{vonessen2026tabasco}. We aggregate with the median, matching their default, and use force-field minimisation of $200$ iterations.

\paragraph{Uniqueness, novelty, diversity.} Uniqueness is the fraction of
distinct canonical SMILES among molecules convertible to SMILES. Novelty is the fraction of those canonical SMILES absent from the training set. Diversity is the mean pairwise Tanimoto distance over ECFP fingerprints with radius $3$ (ECFP6) and $2048$ bits, formed across the whole accumulated sample. Radius, bit count and the distance convention all follow \citet{vonessen2026tabasco}.

\paragraph{Distributional KLs.} For atom counts, atom types, bond types and formal charges we bin the generated sample into the same histogram as the
training marginal and report $D_{\mathrm{KL}}(\text{generated} \,\|\,
\text{target})$.

\subsection{Detailed Results}

\begin{table}[h!]
\centering
\caption{GEOM-Drugs results across two curriculum rounds. Fine-tuned results are mean $\pm$ standard deviation over 3 training seeds, each averaged over 3 sampling seeds $\times$ 1000 attempts. PoseCheck strain is the median per sampling seed, in kcal/mol.}
\label{tab:full-results}
\small
\setlength{\tabcolsep}{4.5pt}
\begin{tabular}{lccc}
\toprule
Metric & Base & Round 1 & Round 2 \\
\midrule
Strict validity & $0.931 \pm 0.011$ & $0.966 \pm 0.005$ & $0.982 \pm 0.001$ \\
RDKit-parseable & $0.963 \pm 0.012$ & $0.985 \pm 0.002$ & $0.992 \pm 0.001$ \\
PoseBusters (of generated) & $0.906 \pm 0.004$ & $0.933 \pm 0.004$ & $0.942 \pm 0.004$ \\
PoseBusters (of parseable) & $0.941 \pm 0.010$ & $0.947 \pm 0.003$ & $0.950 \pm 0.005$ \\
PoseCheck strain (median) & $16.61 \pm 0.41$ & $14.84 \pm 0.52$ & $13.38 \pm 0.53$ \\
Uniqueness & $1.000 \pm 0.000$ & $1.000 \pm 0.000$ & $1.000 \pm 0.000$ \\
Novelty & $0.997 \pm 0.001$ & $0.997 \pm 0.001$ & $0.996 \pm 0.001$ \\
Diversity (ECFP6) & $0.884 \pm 0.001$ & $0.884 \pm 0.001$ & $0.884 \pm 0.001$ \\
Mean size (atoms) & $45.44 \pm 0.19$ & $43.78 \pm 0.16$ & $42.78 \pm 0.08$ \\
Atom-count KL & $0.053 \pm 0.005$ & $0.077 \pm 0.004$ & $0.106 \pm 0.003$ \\
Atom-type KL & $0.0049 \pm 0.0001$ & $0.0054 \pm 0.0004$ & $0.0058 \pm 0.0008$ \\
Bond-type KL & $0.0001 \pm 0.0000$ & $0.0001 \pm 0.0000$ & $0.0002 \pm 0.0000$ \\
Charge-type KL & $0.0001 \pm 0.0000$ & $0.0001 \pm 0.0000$ & $0.0002 \pm 0.0001$ \\
\bottomrule
\end{tabular}
\end{table}

\begin{table}[h!]
\centering
\caption{\textsc{PoseBusters} checks across the two-round curriculum. Check rates are among RDKit-parseable molecules, averaged using the same seed hierarchy as Table~\ref{tab:full-results}. $\Delta$ is round 2 minus base.}
\label{tab:pb-checks}
\small
\setlength{\tabcolsep}{4.5pt}
\begin{tabular}{lcccc}
\toprule
Check & Base & Round 1 & Round 2 & $\Delta$ \\
\midrule
Molecule loaded & 1.000 & 1.000 & 1.000 & $+0.000$ \\
Sanitization & 1.000 & 1.000 & 1.000 & $+0.000$ \\
InChI convertible & 1.000 & 1.000 & 1.000 & $+0.000$ \\
All atoms connected & 0.986 & 0.993 & 0.996 & $+0.010$ \\
Bond lengths & 0.994 & 0.997 & 0.998 & $+0.003$ \\
Bond angles & 0.998 & 0.998 & 0.999 & $+0.001$ \\
Internal steric clash & 0.964 & 0.959 & 0.958 & $-0.006$ \\
Aromatic ring flatness & 1.000 & 1.000 & 1.000 & $+0.000$ \\
Double bond flatness & 0.994 & 0.998 & 0.998 & $+0.004$ \\
Internal energy & 1.000 & 0.999 & 0.999 & $+0.000$ \\
All checks pass (of parseable) & 0.941 & 0.947 & 0.950 & $+0.009$ \\
All checks pass (of generated) & 0.906 & 0.933 & 0.942 & $+0.035$ \\
\bottomrule
\end{tabular}
\end{table}

\begin{figure}[h!]
    \centering
    \includegraphics[width=\linewidth]{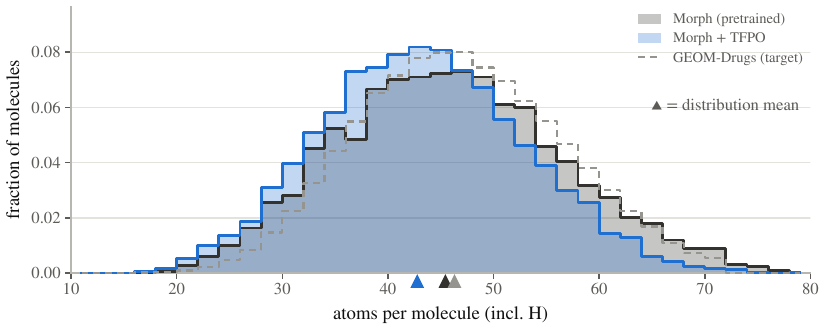}
    \caption{\textbf{Atom-count distributions before and after RL.} Morph pretrained (grey) vs.\ Morph+TFPO (blue), with the GEOM-Drugs target (dashed); triangles mark distribution means. Validity steering shifts mass slightly toward smaller molecules ($45.4\rightarrow42.8$) but leaves the overall shape close to the target, in contrast to the deliberate out-of-distribution shift of Section~\ref{sec:natoms}.}
    \label{fig:geom-atomcount}
\end{figure}

\clearpage

\section{CrossDocked Experiment Details}
\label{app:pocket}

\subsection{Hyperparameters}
\label{app:pocket-hparams}

\begin{table}[htbp]
\centering
\caption{Hyperparameters for the CrossDocked pocket experiment.}
\label{tab:pocket-hparams}
\begin{tabular}{lc}
\toprule
\textbf{Hyperparameter} & \textbf{Value} \\
\midrule
\multicolumn{2}{l}{\emph{Pretraining}}\\
Dataset                          & CrossDocked2020 \\
Split                            & \texttt{split\_by\_name.pt} \\
Train / validation complexes     & 96{,}874 / 3{,}107 \\
Test pockets                     & 100 \\
Atom vocabulary                  & 7 tokens (C, Cl, F, N, O, P, S) \\
Parameters                       & 54.0M \\
Epochs         & 100 \\
\midrule
\multicolumn{2}{l}{\emph{Reinforcement learning}}\\
Updates per pocket               & 100 \\
Group size $G$ ($=$ batch size)  & 32 \\
Integration steps $T$            & 100 \\
$\sigma_{\mathrm{explore}}$      & 0.1 \\
Learning rate                    & $2 \times 10^{-5}$ \\
Clipped passes $\mu$             & 2 \\
Clip threshold $\epsilon$        & 0.2 \\
KL coefficient $\beta$           & 0 \\
Maximum atoms                    & 80 \\
\midrule
\multicolumn{2}{l}{\emph{Reward}}\\
Weights (affinity / QED / SA / diversity / geometry) & 0.55 / 0.15 / 0.15 / 0.10 / 0.05 \\
QED target                       & 0.50 \\
Normalised SA target             & 0.70 \\
Maximum internal clashes         & 0 \\
Gated-out offset                 & $\mu_B - 3\sigma_B$ \\
\bottomrule
\end{tabular}
\end{table}

\subsection{Metrics \& Pocket Scoring}
\label{app:pocket-protocol}

\paragraph{Binding Affinity} The model is conditioned on the $10$~\AA{} pocket carve distributed with CrossDocked2020, while every Vina number is computed against the full, uncropped receptor from the official test set, as in MolCRAFT and MolPilot. We use the Vina scoring conventions shared by MolCRAFT and
MolPilot~\citep{qu2024molcraft,qiu2025piloting}: AutoDock Vina 1.2 Python bindings ~\citep{eberhardt2021vina}, exhaustiveness $8$, and a per-molecule box sized as the generated pose's per-axis extent plus $5$~\AA{} and centered on that pose's bounding-box center. 

Vina Score is \texttt{score\_only} on the generated pose and Vina Min is \texttt{minimize} followed by rescoring. Vina Dock redocks the generated ligand and reports the best scored pose, and the reported RMSD is between the generated pose and that redocked pose. 

Following the reference implementations, we prepare receptors with \texttt{pdb2pqr30 -{}-ff=AMBER} followed by AutoDockTools \texttt{prepare\_receptor4.py}. We validate the pipeline against the crystal reference ligands, with agreement to $0.01$ and $0.02$~kcal/mol on both columns.

\begin{table}[htbp]
\centering
\caption{Reference-ligand scores under our pipeline against the published values.
Both are means over all $100$ test pockets, one crystal ligand each.}
\label{tab:pocket-refrow}
\begin{tabular}{lccc}
\toprule
& Vina Score & Vina Min & Pockets scored \\
\midrule
Published~\citep{qu2024molcraft}  & $-6.36$   & $-6.71$   & $100/100$ \\
Ours                              & $-6.350$  & $-6.694$  & $100/100$ \\
\bottomrule
\end{tabular}
\end{table}

\paragraph{PoseBusters.} Checks are run on the pose as generated, without redocking or force-field relaxation; the intermolecular checks evaluate it directly against
its receptor. \textbf{PB-Valid} follows \citet{qiu2025piloting}. Our crystal-ligand row reproduces their published $95.0\%$.

\paragraph{Other metrics.} Diversity is mean pairwise ECFP Tanimoto distance within a pocket; Size is the mean heavy-atom count; Connected is the fraction of samples that are valid and connected. 

\subsection{Reward for pocket fine-tuning}
\label{app:pocket-reward}

\paragraph{Rank based reward.} We follow DePPA \citep{xue2026deppa} in replacing each property by its within-group rank passed through the inverse normal CDF: this discards magnitude, but bounds every term's contribution to its weight times one rank range. We have $z_k = \Phi^{-1}\!\big(\mathrm{rank}/(G+1)\big)$, and the reward is the weighted sum
$R = \sum_k w_k z_k$. Ties take the average rank, so a term on which every rollout is saturated gives $z_k = 0$ to all of them and drops out of the advantage entirely.

\paragraph{Geometry gate.} A molecule reaches the ranking only if it is
graph-valid, Vina-scorable, and passes a geometry gate built from
\textsc{PoseBusters}: every bond length and every bond angle valid and zero internal steric clashes. We additionally evaluate TFPO without the
PoseBusters geometry gate, retaining the same
pretrained backbone and RL optimization budget.
This isolates the effect of the geometry constraint
on binding affinity and conformational quality.

\paragraph{Terms and weights.} The five ranked terms are affinity $-\mathrm{Vina}/\sqrt[3]{\mathrm{HAC}}$~\citep{shen2024tacogfn}, $\min(\mathrm{QED}/0.5,\,1)$, $\min(\mathrm{SA_{norm}}/0.7,\,1)$, geometry $\min(f_\mathrm{bonds}, f_\mathrm{angles})$, and diversity $1$ minus the mean Tanimoto similarity to the rest of the gated group (RDKit fingerprints, as in MolCRAFT and DePPA). Weights are $0.55 / 0.15 / 0.15 / 0.05 / 0.10$. The QED and SA targets are benchmark levels: above them the term ties and goes inert.

Following DePPA, rollouts that fail the gate are
placed at $\mu - 3\sigma$ below the valid band, where $\mu$ and $\sigma$ are that
band's own mean and standard deviation, which keeps the penalty's relative strength
constant across groups. We add one term: failures are additionally ranked among
themselves by geometry, weighted by $w_\mathrm{geometry}$ because a flat penalty leaves an all-failing group with zero advantage.

\subsection{Results.}

\paragraph{Structural ablations.}
We additionally evaluate the A2 backbone ablation which samples insertion
and deletion decisions from the frozen reference
policy, while optimizing the remaining components.
All configurations use the same reward, RL budget,
and pretrained Morph checkpoint, and are evaluated
over three independent RL seeds.

\begin{table}[h!]
\centering
\scriptsize
\setlength{\tabcolsep}{3pt}
\resizebox{\linewidth}{!}{%
\begin{tabular}{lccccccccc}
\toprule
Method & VS Avg & VM Avg & VD Avg
& QED & SA & Div & Size & Complete & PB-valid \\
\midrule
Reference (published)
& $-6.36$ & $-6.71$ & $-7.45$
& 0.48 & 0.73 & --- & 22.8 & 100.0\% & --- \\

Morph base (no RL)
& $-5.72$ & $-6.83$
& $-7.97$
& 0.55 & 0.71 & 0.73
& 22.8 & 97.4\% & 0.81 \\

DePPA (published)
& $-8.50 \pm 0.12$ & $-8.91$ & $-9.38$
& $0.57 \pm 0.004$ & $0.69 \pm 0.004$
& $0.78 \pm 0.002$ & 21.2 & 95.3\% & --- \\

\midrule
TFPO, gate ON
& $-7.40 \pm 0.05$
& $-8.28 \pm 0.06$
& $-9.14 \pm 0.04$
& $0.60 \pm 0.004$
& $0.82 \pm 0.004$
& $0.75 \pm 0.003$
& $20.6 \pm 0.2$
& $(97.8 \pm 0.3)\%$
& $0.88 \pm 0.009$ \\

TFPO, A2 ref-struct
& $-6.80 \pm 0.07$
& $-7.72 \pm 0.06$
& $-8.69 \pm 0.06$
& $0.61 \pm 0.002$
& $0.82 \pm 0.004$
& $0.77 \pm 0.001$
& $19.7 \pm 0.2$
& $(97.5 \pm 0.1)\%$
& $0.88 \pm 0.004$ \\

\midrule
TFPO, gate OFF
& $-8.85 \pm 0.09$
& $-9.65 \pm 0.07$
& $-10.28 \pm 0.05$
& $0.57 \pm 0.003$
& $0.73 \pm 0.008$
& $0.71 \pm 0.001$
& $23.4 \pm 0.1$
& $(95.0 \pm 0.5)\%$
& $0.61 \pm 0.03$ \\

\bottomrule
\end{tabular}%
}
\caption{\textbf{CrossDocked2020: binding affinity
and molecular properties.}
TFPO results are mean $\pm$ standard deviation over
three independent training seeds on 100 test pockets,
with 100 ligands per pocket.
VS, VM, and VD denote Vina Score, Vina Min, and
Vina Dock, respectively. A2 isolates structural
policy optimization; gate ON/OFF compares reward
configurations with and without the PoseBusters
geometry gate.}
\label{tab:pocket-full-results}
\end{table}

\begin{table}[h!]
\centering
\small
\setlength{\tabcolsep}{4pt}
\resizebox{\linewidth}{!}{%
\begin{tabular}{lcccccc}
\toprule
Method & SE 25\% & SE 50\% & SE 75\%
& Clash & RMSD $<2$\,\AA & PB-valid \\
\midrule
Reference (published)
& 34 & 107 & 196 & 5.51 & 34.0\% & --- \\

Morph base (no RL)
& 18.9 & 51.0 & 125.0
& 8.24 & 25.0\% & 0.81 \\

DePPA (published)
& 108 & 299 & 702 & 5.59 & 51.8\% & --- \\

\midrule
TFPO, gate ON
& $27.0 \pm 0.6$
& $53.0 \pm 0.5$
& $106.7 \pm 3.1$
& $5.08 \pm 0.23$
& $(37.4 \pm 0.8)\%$
& $0.88 \pm 0.009$ \\

TFPO, A2 ref-struct
& $24.3 \pm 2.2$
& $48.9 \pm 3.3$
& $98.4 \pm 6.8$
& $5.04 \pm 0.18$
& $(32.0 \pm 0.9)\%$
& $0.88 \pm 0.004$ \\

\midrule
TFPO, gate OFF
& $85.0 \pm 5.3$
& $198.7 \pm 16.4$
& $549.3 \pm 85.3$
& $5.82 \pm 0.10$
& $(51.3 \pm 1.5)\%$
& $0.61 \pm 0.03$ \\

\bottomrule
\end{tabular}%
}
\caption{\textbf{CrossDocked2020: conformational quality.}
Strain energy (SE) is reported at the 25th, 50th
(median), and 75th percentiles; lower values indicate
less conformational strain. Clash measures steric
overlap, while RMSD $<2$\,\AA{} is the fraction of
poses within 2\,\AA{} of their redocked conformations.
TFPO results are mean $\pm$ standard deviation over
three independent training seeds.}
\label{tab:pocket-conformational-quality}
\end{table}

The structural ablations preserve similar
geometric validity but achieve weaker binding affinity than full TFPO. Removing the geometry gate instead improves affinity substantially, while increasing conformational strain.

\subsection{Computational Cost}
\label{app:pocket-cost}

We match DePPA's optimization budget: $100$ policy updates per pocket with a batch of $32$ ligands. Under that budget our run takes $26.8$ minutes per pocket on a single RTX~4090 ($16.09$\,s per update), against the $26$ minutes on an NVIDIA~A100 reported for DePPA.

At this matched budget TFPO attains a Vina Score of $-8.85 \pm 0.09$ against DePPA's $-8.50 \pm 0.12$ (three training seeds, $100$ test pockets, scored with DePPA's own evaluation pipeline), while median strain energy is a third lower
($198.7$ versus $299$).

Table~\ref{tab:pocket-cost} reports the per-update breakdown. Vina's per-ligand pairwise precalculation and the PoseBusters geometry evaluation, dominate computational cost, the latter being a component DePPA does not compute at all. Evaluating the insertion and deletion policy densities (the trans-dimensional machinery) adds $0.109$\,s, under $1\%$ of an update.

\begin{table}[htbp]
\centering
\small
\begin{tabular}{lcc}
\toprule
Component & Time/update & Share \\
\midrule
\multicolumn{3}{l}{\emph{Reward oracle (32 ligands)}} \\
\quad Vina ligand setup & $5.317 \pm 1.448$\,s & 33.0\% \\
\quad \textsc{PoseBusters} geometry evaluation & $2.485 \pm 0.510$\,s & 15.4\% \\
\quad RDKit properties & $0.081 \pm 0.010$\,s & 0.5\% \\
\quad Vina \texttt{score()} & $0.005$\,s & 0.03\% \\
\midrule
\multicolumn{3}{l}{\emph{Policy (GPU)}} \\
\quad Policy forward replay (2 passes) & $4.575 \pm 0.372$\,s & 28.4\% \\
\quad Rollout ($T=100$) & $3.178 \pm 1.592$\,s & 19.7\% \\
\quad Log-density replay (2 passes) & $0.453 \pm 0.056$\,s & 2.8\% \\
\quad\quad of which structural scoring & $0.109 \pm 0.052$\,s & 0.7\% \\
\midrule
Total (one oracle worker) & $16.09$\,s & 100\% \\
\bottomrule
\end{tabular}
\caption{Wall-clock breakdown of one CrossDocked per-pocket TFPO update at
DePPA's budget of $100$ updates.}
\label{tab:pocket-cost}
\end{table}

\end{document}